\documentclass[11pt,reqno]{amsart}
\usepackage{fullpage,times,graphicx,amssymb,amsmath,psfrag,xcolor,natbib}
\usepackage{amsthm}
\usepackage{mathtools}
\usepackage{enumitem}
\usepackage[colorlinks,citecolor=bbluegray,linkcolor=ddarkbrown,urlcolor=blue,breaklinks]{hyperref}
\usepackage[nameinlink,capitalize,noabbrev]{cleveref}
\usepackage{bbding}
\usepackage[Tol]{colorblind}
\usepackage{algorithm,algorithmicx,algpseudocode}

\algnewcommand{\IIf}[1]{\State\algorithmicif\ #1\ \algorithmicthen}
\algnewcommand{\EndIIf}{\unskip\ \algorithmicend\ \algorithmicif}

\usepackage{booktabs}
\usepackage{tabularx}
\usepackage[table]{xcolor}
\usepackage{array}

\definecolor{contribution}{RGB}{235,243,250}

\newif\ifshowtodos
\showtodostrue

\usepackage{subcaption}
\usepackage{pgfplots}
\pgfplotsset{compat=1.18} 

\usepackage{pgf}
\usepackage{lmodern}

\usepackage{soul}
\usepackage{comment}

\definecolor{ddarkbrown}{rgb}{0.5,0.2,0.05} \definecolor{bbluegray}{rgb}{0.05,0,0.5}

\newtheorem{theorem}{Theorem}[section]

\newtheorem{definition}[theorem]{Definition}
\newtheorem{lemma}[theorem]{Lemma}
\newtheorem{corollary}[theorem]{Corollary}
\renewenvironment{proof}{\noindent\textbf{Proof.}}{\QED\bigskip}

\newtheorem*{theorem*}{Theorem}
\newtheorem*{proposition*}{Proposition}
\newtheorem*{lemma*}{Lemma}
\newtheorem*{corollary*}{Corollary}

\DeclarePairedDelimiter{\norm}{\lVert}{\rVert}

\DeclareMathOperator{\tr}{tr}

\newcommand{\BEAS}{\begin{eqnarray*}}
\newcommand{\EEAS}{\end{eqnarray*}}
\newcommand{\BEA}{\begin{eqnarray}}
\newcommand{\EEA}{\end{eqnarray}}
\newcommand{\BEQ}{\begin{equation}}
\newcommand{\EEQ}{\end{equation}}
\newcommand{\BIT}{\begin{itemize}}
\newcommand{\EIT}{\end{itemize}}
\newcommand{\BNUM}{\begin{enumerate}}
\newcommand{\ENUM}{\end{enumerate}}

\newcommand{\BA}{\begin{array}}
\newcommand{\EA}{\end{array}}

\newcommand{\eg}{{\it e.g.}}
\newcommand{\ie}{{\it i.e.}}

\newcommand{\reals}{{\mathbb R}}

\newcommand{\diag}{\mathop{\bf diag}}

\newcommand{\op}{\mathrm{op}}
\newcommand{\T}{^{\top}}

\newcommand{\QED}{~~\rule[-1pt]{6pt}{6pt}}

\let \oldsection \section
\renewcommand{\section}{\vspace{3ex plus 1ex}\oldsection}

\usepackage[inkscapelatex=true]{svg}

\DeclareMathOperator{\rank}{rank}

\title{Sharp worst-case Kurdyka--{\L}ojasiewicz exponents\\ for deep matrix factorization}

\author{Ali Elhishi}
\address{CNRS \& D.I., UMR 8548,\vskip 0ex
\'Ecole Normale Sup\'erieure, Paris, France.}
\email{ali.abdelfatah-elhishi@inria.fr}

\author{Christophe Roux}
\address{CNRS \& D.I., UMR 8548,\vskip 0ex
\'Ecole Normale Sup\'erieure, Paris, France.}
\email{christophe.roux@inria.fr}

\author{Alexandre d'Aspremont}
\address{CNRS \& D.I., UMR 8548,\vskip 0ex
\'Ecole Normale Sup\'erieure, Paris, France.}
\email{aspremon@ens.fr}

\keywords{}
\date{\today}
\subjclass[2010]{}

\begin{document}
\begin{abstract}
We establish sharp worst-case Kurdyka--{\L}ojasiewicz (K{\L}) exponents for deep matrix factorization. For the loss $H(W)=\norm{W_L\cdots W_1-M}_{\mathrm F}^2$ with nonzero target $M$, we prove a K{\L} inequality with exponent $1-1/(2L)$ and explicit constants, valid uniformly at sufficiently small loss when the first and last factors, $W_1$ and $W_L$, have bounded operator norm. No balancedness assumptions or bounds on intermediate factors are required. The exponent is sharp when every layer dimension exceeds $\operatorname{rank}(M)$. When the smallest layer width equals $\rank(M)$, the inequality holds with exponent $1/2$. Numerical experiments illustrate how depth, initialization, and algorithmic schemes influence convergence behavior, revealing regimes in which observed convergence rates closely match our sharp worst-case predictions.
\end{abstract}

\maketitle

\section{Introduction}\label{sec:intro}
Given the matrix variables $W = (W_1,\ldots,W_L)$ with $W_i \in \reals^{d_i \times d_{i-1}}$, $L \geq 1$, widths $d_0,\ldots,d_L$ and a nonzero target matrix $M \in \reals^{d_L \times d_0}$, we focus on a deep matrix factorization problem written
\begin{equation}\label{eq:main-prob}
\mbox{minimize}~H(W) \triangleq \norm{W_L \cdots W_1 - M}^2_{\mathrm F}.
\end{equation}
Our goal here is to establish sharp worst-case Kurdyka--{\L}ojasiewicz (K{\L}) exponents for this problem. Deep matrix factorization and deep linear networks are often used as a simplified proxy for more complex deep architectures to study optimization landscapes and dynamics. In a previous paper \citep{elhishiRestartAdaptiveAcceleration2026}, we described experiments on deep matrix factorization using a stochastic gradient method tailored to adapt to K{\L} inequalities and showed, empirically, that complexity was increasing with depth in some instances. This paper seeks to quantify these observations.

\subsection{Related work}
For $L=2$, matrix factorization has been studied through local regularity conditions and landscape analyses; see \citet{chiNonconvexOptimizationMeets2019} for a survey. \citet{zhuGlobalOptimalityLowrank2017} establish a strict-saddle landscape after adding a regularizer. For the unregularized loss in the exactly parameterized case, \citet{yeGlobalConvergenceGradient2021} prove convergence of gradient descent from small Gaussian initialization, with an eventual linear rate. In overparameterized asymmetric factorization, \citet{doi:10.1137/22M1519833} show that gradient descent from small random initialization sequentially recovers principal components and yields accurate low-rank approximations with early stopping. \citet{wardConvergenceAlternatingGradient2023} obtain convergence guarantees for alternating gradient descent from a specially scaled, unbalanced initialization. In overparameterized symmetric matrix sensing, \citet{stogerSmallRandomInitialization2021} show that small random initialization induces spectral alignment and subsequent recovery guarantees.

The loss landscape of \eqref{eq:main-prob} is by now well understood. For $L=2$ every local minimizer is global and all other critical points are saddles \citep{baldiNeuralNetworksPrincipal1989}; this persists for arbitrary depth \citep{kawaguchiDeepLearningPoor2016,Trager2020Pure}. The absence of spurious local minima also extends to general differentiable convex losses when every hidden width is at least $\min(d_0,d_L)$ \citep{laurentDeepLinearNetworks2018}, although for $L\ge 3$ some saddles are non-strict, with positive semidefinite Hessian \citep{kawaguchiDeepLearningPoor2016}.

K{\L} inequalities date back to the work of \citet{lojasiewicz1963topological} and \citet{kurdykaGradientsFunctionsDefinable1998}. \citet{nemirovskiiOptimalMethodsSmooth1985} show optimal complexity bounds for smooth convex optimization using K{\L}-like assumptions and restart schemes. The seminal work of \citet{doi:10.1137/050644641} generalizes these inequalities to subanalytic functions and derives a number of early convergence results, extended by e.g. \citet{attouchConvergenceDescentMethods2013,bolteErrorBoundsComplexity2017} to a much broader class of methods.

The convergence of gradient methods on~\eqref{eq:main-prob} has been analyzed along two directions. The first direction imposes conditions at initialization. One work requires approximate balancedness, i.e.,  $W_{i+1}\T W_{i+1}\approx W_iW_i\T$, which is preserved by gradient flow \citep{aroraOptimizationDeepNetworks2018}, together with a deficiency margin on the initial product and yields linear convergence of gradient descent when the target $M$ has full rank and the hidden widths are at least $\min(d_0,d_L)$ \citep{arora2018a}. A separate analysis establishes linear convergence from Gaussian initialization when the layers are sufficiently wide \citep{duWidthProvablyMatters2019}. Initialization can nevertheless lead to exponential dependence on depth: even one-dimensional networks initialized near the origin can require $\exp(\Omega(L))$ iterations \citep{shamirExponentialConvergenceTime2019}. For two-layer networks, \citet{chitourGeometricApproachGradient2023} and \citet{minExplicitRoleInitialization2021} obtain exponential convergence guarantees for gradient flow under conditions on the initial imbalance. \citet{xuLinearConvergenceGradient2023} establish linear convergence of gradient descent at finite width and step size, with rates depending on the imbalance and margin at initialization. 
The second direction establishes convergence from general initializations without identifying an explicit Łojasiewicz exponent: using {\L}ojasiewicz's theorem for the analytic function $H$, \citet{bahLearningDeepLinear2022} and \citet{nguegnangConvergenceGradientDescent2024} prove that gradient flow and gradient descent converge to a critical point, almost surely a global minimizer when $L=2$, while for $L\ge 3$ the limiting product minimizes the loss over matrices of its limiting rank. For scalar-output regression under their initialization assumptions, \citet{marionDeepLinearNetworks2024} prove Polyak--{\L}ojasiewicz inequalities along gradient-flow trajectories, and use arguments (AM-GM, telescoping gradient product) similar to ours to study sharpness, defined in their work as the largest eigenvalue of the Hessian.

Implicit-bias analyses further highlight the role of small initialization. For a specific initialization shape, \citet{varreSpectralBiasTwolayer2023} show that gradient flow on two-layer linear networks develops approximately low-rank hidden representations as the initialization scale decreases. \citet{pesmeSaddletoSaddleDynamicsDiagonal2023} characterize a saddle-to-saddle limiting trajectory for two-layer diagonal networks as initialization vanishes, explicitly identifying the visited saddles and transition times. These results motivate studying convergence in regimes with low-rank or sparse structure.

Closest to our work, recent papers compute or characterize {\L}ojasiewicz exponents at non-isolated minimizers. \citet{joszComputingKurdykaLojasiewiczExponents2026} develop calculus rules for the Kurdyka--{\L}ojasiewicz (K{\L}) exponent based on the rank theorem and on invariance under Lie group actions, and apply them to matrix factorization, matrix sensing and linear networks. For two layers and $\operatorname{rank}M<\min\lbrace d_0,d_1,d_2\rbrace$ they show the exponent is $1/2$ at almost every global minimizer and $3/4$ in the worst-case, while for deeper networks they establish exponent $1/2$ under suitable width and full-row-rank conditions. \citet{chen2026error} establish an error bound, hence exponent $1/2$, at every critical point of the regularized loss $\norm{W_L\cdots W_1-M}_{\mathrm F}^2+\sum_l\lambda_l\norm{W_l}_{\mathrm F}^2$, under a width assumption and a non-degeneracy condition on $(\lambda_l)$ that they show to be necessary. Finally, \citet{rebjockFastConvergenceNonisolated2025} prove that for $C^2$ functions the Polyak--{\L}ojasiewicz inequality, the error bound, quadratic growth and the Morse--Bott property are equivalent, extending \citet{feehanMorseBottProperty2020} beyond the analytic setting.

\subsection{Contributions}
Our main contribution is an explicit gradient inequality 
\[
  \norm{\nabla H}\ge cH^{1-1/(2L)},
\]
valid uniformly at sufficiently small loss when the first and last factors have bounded operator norm, without balancedness assumptions or bounds on intermediate factors in \Cref{thm:gradient-inequality}. We then show that the exponent is sharp when $\rank M < \min_{0\le i \le L}d_i$ in \Cref{thm:tightness}, recovering the two-layer worst-case value $3/4$ and extending it to arbitrary depth. This improves to $1/2$ when $\rank M = \min_{0\le i \le L}d_i$, cf. \Cref{cor:full-rank-target}, which corresponds to the full rank case of \citet{joszComputingKurdykaLojasiewiczExponents2026}. For bounded gradient descent trajectories that remain in the small-loss region, a sufficiently small constant step therefore yields $H(W^{(k)})=O(k^{-L/(L-1)})$ for $L\ge2$ (cf. \Cref{sec:numerical-experiments}), while the full-rank exponent $1/2$ yields linear loss decay. We also obtain exponent $1-1/(qL)$ for the power loss $\norm{W_L\cdots W_1-M}_{\mathrm F}^q$, $q\ge1$, in \Cref{cor:power-loss-gradient-inequality} and extend the analysis to matrix sensing under a restricted lower isometry assumption in \Cref{sec:matrix-sensing}.

We perform numerical experiments on various degenerate and non-degenerate instances using both gradient descent (GD) and stochastic gradient descent (SGD), identifying regimes in which observed gradient-loss slopes and convergence rates closely match the worst-case predictions, and illustrate their dependence on initialization and update scheme.

\section{Kurdyka--{\L}ojasiewicz Inequality}
\label{sec:kl}
We show our main results in this section. We start with some technical lemmas, show a uniform K{\L} inequality for problem~\eqref{eq:main-prob}, then prove that its exponent is tight. 

\subsection{Preliminaries}
\label{subsec:preliminaries}
Define
\[
  P(W) = W_L \cdots W_1, \qquad
  H(W) = \norm{P(W)-M}_{\mathrm F}^2, \qquad
  R = R(W) \triangleq P(W)-M.
\]
Let $r = \rank M$ and write $M = U\Sigma V^{\top}$ for a thin SVD, {\ie} $U \in \reals^{d_L \times r}$, $\Sigma \in \reals^{r \times r}$ and $V \in \reals^{d_0 \times r}$ with $U^{\top} U = V^{\top} V = I_r$. Let $\sigma_r = \sigma_r(M) > 0$ denote its smallest positive singular value, and $m \triangleq \min(d_0,d_L)$. 

Let $\Gamma_i = W_{i-1} \cdots W_1$ and $\Lambda_i = W_L \cdots W_{i+1}$ (empty products are identities), so that $P = \Lambda_i W_i \Gamma_i$. We show in \Cref{app:differentiating-product} that
\begin{equation}
  \label{eq:gradient}
  \nabla_{W_i} H = 2\Lambda_i^{\top} R\Gamma_i^{\top}, \qquad
  \norm{\nabla H}^2 = \sum_{i=1}^L \norm{\nabla_{W_i} H}_{\mathrm F}^2.
\end{equation}
We now establish some basic properties of the residual $R$.

\subsubsection{Tangential and normal residual}
We decompose the residual $R$ into a tangential residual $R_T$ and a normal residual $R_N$ such that $R=R_T+R_N$ with
\begin{equation}
  \label{eq:residual-decomposition}
  \begin{aligned}
    R_N &\triangleq (I-UU^{\top})R(I-VV^{\top}), \\
    R_T &\triangleq RVV^{\top} + UU^{\top} R(I-VV^{\top}),
  \end{aligned}
\end{equation}
so that $\norm{R}_{\mathrm F}^2 = \norm{R_T}_{\mathrm F}^2 + \norm{R_N}_{\mathrm F}^2$. The next lemma shows that the target $M$ only interacts with the tangential part of the residual, and that $R_T$ is controlled by $RV$ and $U^{\top} R$.

\begin{lemma}
  \label{lem:tangential-residual-identities}
  The tangential part $R_T$ of the residual satisfies
  \begin{equation}
    \label{eq:tangential-residual-identities}
    RM^{\top} = R_TM^{\top}, \qquad
    M^{\top} R = M^{\top} R_T, \qquad
    \norm{RV}_{\mathrm F} + \norm{U^{\top} R}_{\mathrm F}
    \geq \norm{R_T}_{\mathrm F}.
  \end{equation}
\end{lemma}

\begin{proof}
  Since $U^{\top} U=V^{\top} V=I_r$,
  \[
    U^{\top}(I-UU^{\top})=0, \qquad (I-VV^{\top})V=0,
  \]
  and hence the definition of $R_N$ gives $U^{\top} R_N=0$ and $R_NV=0$. Using $R=R_T+R_N$, we obtain
  \[
    RV=R_TV, \qquad U^{\top} R=U^{\top} R_T.
  \]
  Moreover, $M^{\top}=V\Sigma U^{\top}$, so
  $R_NM^{\top}=(R_NV)\Sigma U^{\top}=0$ and
  $M^{\top} R_N=V\Sigma(U^{\top} R_N)=0$. Together with $R=R_T+R_N$, this gives the two identities in \eqref{eq:tangential-residual-identities}.

  For the inequality, we use the expression for $R_T$ in \eqref{eq:residual-decomposition} and the triangle inequality:
  \[
    \begin{aligned}
      \norm{R_T}_{\mathrm F}
      &\leq \norm{RVV^{\top}}_{\mathrm F}
        +\norm{UU^{\top} R(I-VV^{\top})}_{\mathrm F} \\
      &=\norm{RV}_{\mathrm F}
        +\norm{U^{\top} R(I-VV^{\top})}_{\mathrm F} \\
      &\leq\norm{RV}_{\mathrm F}+\norm{U^{\top} R}_{\mathrm F}.
    \end{aligned}
  \]
  Here the equality uses the orthonormal columns of $U$ and $V$, while the final inequality uses that an orthogonal projection cannot increase the Frobenius norm.
\end{proof}

\subsection{Technical lemmas}
Our goal is to show that $\norm{\nabla H(W)}\geq c\norm{R}_{\mathrm F}^{2-1/L}$ for some constant $c>0$ in the small-loss region; since $H=\norm{R}_{\mathrm F}^2$, this is the gradient inequality of \Cref{thm:gradient-inequality}. The proof distinguishes two regimes according to the size of the tangential residual $R_T$. When $R_T$ is not too small, the gradient is bounded below at first order in $\norm{R_T}_{\mathrm F}$ (\Cref{lem:tangential-first-order}). When $R_T$ is small, the residual is almost entirely normal and a higher-order argument is needed: we bound $\norm{\nabla H}$ from below through the product of the $L$ gradient blocks (\Cref{lem:gradient-block-identity}), and we show that this product is close to an explicit function of $R_N$ (\Cref{lem:target-enters-Q}).

We first treat the case where the tangential residual is not too small. The norms of the outermost gradient blocks $\nabla_{W_L}H$ and $\nabla_{W_1}H$ are bounded below in terms of $\norm{RV}_{\mathrm F}$ and $\norm{U^{\top} R}_{\mathrm F}$, which together control $\norm{R_T}_{\mathrm F}$ by \Cref{lem:tangential-residual-identities}. As a result, the gradient is bounded below linearly in $\norm{R_T}_{\mathrm F}$, up to an error of order $\norm{R}_{\mathrm F}^2$. This settles the first regime in the proof of \Cref{thm:gradient-inequality}.

\begin{lemma}
  \label{lem:tangential-first-order}
  If $W_1,W_L\neq 0$, then
  \[
    \norm{\nabla H(W)}
    \geq \frac{\sigma_r\norm{R_T}_{\mathrm F}-2\norm{R}_{\mathrm F}^2}
      {\max(\norm{W_1}_{\mathrm{op}},\norm{W_L}_{\mathrm{op}})}.
  \]
\end{lemma}

\begin{proof}
  By \eqref{eq:gradient}, we have that $\nabla_{W_L}H=2R\Gamma_L^{\top}$ and $P=W_L\Gamma_L$ so in particular $RP^{\top}=R\Gamma_L^{\top} W_L^{\top}$. Hence we can bound $2\norm{RP^{\top}}_F$ to get 
  \[
    \norm{\nabla_{W_L}H}_{\mathrm F}
    \geq \frac{2\norm{RP^{\top}}_{\mathrm F}}{\norm{W_L}_{\mathrm{op}}}.
  \]
   Since $P^{\top}=M^{\top}+R^{\top}$, the reverse triangle inequality yields
   \[
   \norm{RP^\top}_F \geq \norm{RM^\top}_F -\norm{RR^\top}_F.
   \]
   To estimate $\norm{RM^{\top}}_{\mathrm F}$, we use the thin SVD $M=U\Sigma V^{\top}$, which gives $RM^{\top}=RV\Sigma U^{\top}$. Since $U^{\top} U=I_r$, we have $\norm{RM^{\top}}_{\mathrm F}=\norm{RV\Sigma}_{\mathrm F}$. Moreover, writing $v_j$ for the columns of $V$, each diagonal entry $\sigma_j(M)$ of $\Sigma$ is at least $\sigma_r$, so
  \[
    \norm{RV\Sigma}_{\mathrm F}^2
    =\sum_{j=1}^r\sigma_j(M)^2\norm{Rv_j}_2^2
    \geq\sigma_r^2\sum_{j=1}^r\norm{Rv_j}_2^2
    =\sigma_r^2\norm{RV}_{\mathrm F}^2.
  \]
  Thus $\norm{RM^{\top}}_{\mathrm F}\geq\sigma_r\norm{RV}_{\mathrm F}$. Now $\norm{RR^{\top}}_{\mathrm F}\leq\norm{R}_{\mathrm F}^2$ yields
  \[
    \norm{RP^{\top}}_{\mathrm F}
    \geq \sigma_r\norm{RV}_{\mathrm F}-\norm{R}_{\mathrm F}^2.
  \]
  Symmetrically,
  \[
    \norm{\nabla_{W_1}H}_{\mathrm F}
    =2\norm{\Lambda_1^{\top} R}_{\mathrm F}
    \geq \frac{2\norm{P^{\top} R}_{\mathrm F}}{\norm{W_1}_{\mathrm{op}}},
    \qquad
    \norm{P^{\top} R}_{\mathrm F}
    \geq\sigma_r\norm{U^{\top} R}_{\mathrm F}-\norm{R}_{\mathrm F}^2.
  \]
  We take the larger of the two gradient-block norms and use \eqref{eq:tangential-residual-identities}:
  \[
    \max(\norm{RV}_{\mathrm F},\norm{U^{\top} R}_{\mathrm F})
    \geq \tfrac12\norm{R_T}_{\mathrm F}.
  \]
  The claimed bound follows.
\end{proof}

When $R_T$ is small compared with $R$, \Cref{lem:tangential-first-order} no longer provides a useful bound. In this regime the residual is almost entirely normal. The next lemma shows that the product of the gradient blocks is a matrix polynomial $Q$ of degree $2L-1$ in $R$, and that $\norm{\nabla H}$ is bounded below by a multiple of $\sigma_1(Q)^{1/L}$. If $\sigma_1(Q)$ is of order $\norm{R}_{\mathrm F}^{2L-1}$, this gives a lower bound of order $\norm{R}_{\mathrm F}^{2-1/L}$, which is the exponent in \cref{thm:gradient-inequality}.

\begin{lemma}
  \label{lem:gradient-block-identity}
  For $W=(W_1,\ldots,W_L)$, we have
  \[
    (\tfrac12\nabla_{W_L}H(W))\cdots(\tfrac12\nabla_{W_1}H(W)) = R(P^{\top} R)^{L-1}\triangleq Q,
  \]
  and
  \begin{equation}
    \label{eq:gradient-from-Q}
    \norm{\nabla H(W)}\geq 2\sqrt{L}\,\sigma_1(Q)^{1/L}.
  \end{equation}
\end{lemma}

\begin{proof}
  For $2\leq i\leq L$, $\Lambda_{i-1}\Gamma_i=(W_L\cdots W_i)(W_{i-1}\cdots W_1)=P$. By~\eqref{eq:gradient}, we can write $\frac12\nabla_{W_i}H=\Lambda_i\T R\Gamma_i\T$. Using $\Lambda_L=I_{d_L}$ and $\Gamma_1=I_{d_0}$ gives
  \[
    (\tfrac12\nabla_{W_L}H)\cdots(\tfrac12\nabla_{W_1}H)
    =R(\Gamma_L^{\top}\Lambda_{L-1}^{\top})R\cdots
      (\Gamma_2^{\top}\Lambda_1^{\top})R
    =R(P^{\top} R)^{L-1}.
  \]
  Submultiplicativity of the Frobenius norm and $\norm{A}_{\mathrm{op}}\leq\norm{A}_{\mathrm F}$ give
  \[
    \prod_{i=1}^L\norm{\nabla_{W_i}H}_{\mathrm F} \geq \norm{\nabla_{W_L}H\cdots\nabla_{W_1}H}_{\mathrm F} \geq \norm{\nabla_{W_L}H\cdots\nabla_{W_1}H}_{\mathrm{op}}
    = 2^L\sigma_1(Q).
  \]
  The arithmetic--geometric mean inequality together with~\eqref{eq:gradient} then yields
  \[
    \norm{\nabla H}^2
    \geq L\prod_{i=1}^L\norm{\nabla_{W_i}H}_{\mathrm F}^{2/L}
    \geq 4L\,\sigma_1(Q)^{2/L}.
  \]
  which is the desired result.
\end{proof}

It remains to show that $\sigma_1(Q)$ is of order $\norm{R}_{\mathrm F}^{2L-1}$ when $R_T$ is small. To this end, we compare $Q$ with $Q_N=R_N(R_N^{\top}R_N)^{L-1}$, which is the value of $Q$ when the residual is purely normal. The singular values of $Q_N$ are $\sigma_j(R_N)^{2L-1}$, so $\sigma_1(Q_N)$ is of order $\norm{R}_{\mathrm F}^{2L-1}$ whenever $R_N$ carries most of $R$. The next lemma bounds $Q-Q_N$ by terms that each contain at least one factor $\norm{R_T}_{\mathrm F}$. In the second regime this error is negligible, and $\sigma_1(Q)$ inherits the lower bound on $\sigma_1(Q_N)$.

\begin{lemma}
  \label{lem:target-enters-Q}
  Define $Q_N\triangleq R_N(R_N^{\top} R_N)^{L-1}$, whose singular values are
  $\sigma_j(R_N)^{2L-1}$, then
  \begin{equation}
  \label{eq:Q-normal-error}
    \norm{Q-Q_N}_{\mathrm F}
    \leq 2^{2L-1}\norm{R_T}_{\mathrm F}\norm{R}_{\mathrm F}^{2L-2} 
    +\sum_{j=1}^{L-1}\binom{L-1}{j}
    \norm{M}_{\mathrm F}^j\norm{R_T}_{\mathrm F}^{j+1}
    \norm{R}_{\mathrm F}^{2L-2-2j}.
  \end{equation}
\end{lemma}

\begin{proof}
  If $L=1$, then $Q=R$ and $Q_N=R_N$, so the estimate reduces to $\norm{R_T}_{\mathrm F}\leq2\norm{R_T}_{\mathrm F}$. Assuming $L\geq2$, since $P^{\top}=R^{\top}+M^{\top}$, we expand
  \[
    Q=R\underbrace{(R^{\top}+M^{\top})R\cdots(R^{\top}+M^{\top})R}_{L-1\text{ factors of }P^{\top} R}
      =\sum_{S\subseteq\{1,\ldots,L-1\}}T_S,
  \]
  where $S$ records the positions at which $M^{\top}$ is selected. More precisely,
  \[
    T_S=RB_1R\cdots B_{L-1}R, \qquad
    B_i=\begin{cases}
      M^{\top},&i\in S,\\
      R^{\top},&i\notin S.
    \end{cases}
  \]
  For $S=\varnothing$, we have $T_{\varnothing}=R(R^{\top} R)^{L-1}$, which contains $2L-1$ residual factors. Substituting $R=R_N+R_T$ in each of them (and transposing where appropriate), the term containing only $R_N$ and $R_N^{\top}$ is $Q_N$. Each of the other $2^{2L-1}-1$ terms contains at least one $R_T$ or $R_T^{\top}$. Submultiplicativity and $\norm{R_N}_{\mathrm F},\norm{R_T}_{\mathrm F}\leq\norm{R}_{\mathrm F}$ therefore give
  \[
    \norm{T_{\varnothing}-Q_N}_{\mathrm F}
    \leq(2^{2L-1}-1)\norm{R_T}_{\mathrm F}\norm{R}_{\mathrm F}^{2L-2}.
  \]
  This is bounded by the first term in \eqref{eq:Q-normal-error}.

  Now, fix $S$ with $\lvert S\rvert=j>0$. The product $T_S$ contains $j$ copies of $M^{\top}$ and $2L-1-j$ residual factors. Each $M^{\top}$ is immediately preceded and followed by an $R$. By \eqref{eq:tangential-residual-identities}, $RM^{\top}=R_TM^{\top}$ and $M^{\top} R=M^{\top} R_T$, so these neighboring residual factors can all be replaced by $R_T$. Thus, at least $j+1$ residual factors can be replaced by $R_T$. Bounding every remaining residual-factor norm by $\norm{R}_{\mathrm F}$ gives
  \[
    \norm{T_S}_{\mathrm F}
    \leq\norm{M}_{\mathrm F}^j\norm{R_T}_{\mathrm F}^{j+1}
      \norm{R}_{\mathrm F}^{2L-2-2j}.
  \]
  There are $\binom{L-1}{j}$ subsets of size $j$. Summing these bounds over $j=1,\ldots,L-1$ and adding the estimate for $T_{\varnothing}-Q_N$ proves \eqref{eq:Q-normal-error} by the triangle inequality. Finally, an SVD of $R_N$ shows that the singular values of $Q_N=R_N(R_N^{\top} R_N)^{L-1}$ are $\sigma_j(R_N)^{2L-1}$.
\end{proof}

The key observation in the above proof is that $R_N M^\top = M^\top R_N = 0$, so every occurrence of $M^\top$ in the expansion of $Q$ is necessarily sandwiched between tangential residual factors. Consequently, a term containing $j\geq1$ occurrences of $M^\top$ involves at least $j+1$ factors of $R_T$. In particular, all terms explicitly involving $M$ are at least quadratic in $R_T$, which allows us to control their contribution when the tangential residual is small relative to the full residual.

\subsection{Main Result}
\label{subsec:main-result}
Combining the lemmas above, we now establish the main gradient inequality. The proof distinguishes two regimes, depending on the norm of the tangential residual $R_T$ relative to that of the normal residual $R_N$.

\begin{theorem}
  \label{thm:gradient-inequality}
  Let $\beta > 0$, $H(W) = \norm{W_L \cdots W_1 - M}^2_{\mathrm F}$ where $W = (W_1,\ldots,W_L)$ with $W_i \in \reals^{d_i \times d_{i-1}}$.
  Then for every $W$ with $\norm{W_1}_{\mathrm{op}} \leq \beta$, $\norm{W_L}_{\mathrm{op}} \leq \beta$ and \[H(W) \leq \epsilon \triangleq \min\left\{1,\left(\frac{\eta\sigma_r}{4}\right)^{2L}\right\},\quad \text{where }  \eta \triangleq \frac{(2\sqrt{m})^{-(2L-1)}}{2\bigl(2^{2L-1}+(1+\norm{M}_{\mathrm F})^{L-1}\bigr)}\]
we have that
  \[
    \norm{\nabla H(W)} \geq c\,H(W)^{1-\frac{1}{2L}},
  \]
with $c \triangleq \min\left\{\frac{\eta\sigma_r}{2\beta},\,2^{1-\frac{1}{L}}\sqrt{L}\,(2\sqrt{m})^{-(2-\frac{1}{L})}\right\}$.
\end{theorem}

\begin{proof}
  Note that $m = \min(d_0,d_L)$ and $L\geq 1$ mean $\eta\leq\frac14$. We also have $\sigma_r \leq \norm{M}_F$. When $\norm{M}_{\mathrm F}\leq 1$, $\epsilon\leq(\norm{M}_{\mathrm F}/16)^{2L}<\norm{M}_{\mathrm F}^2$ and when $\norm{M}_{\mathrm F}>1$, we use $\epsilon\le1<\norm{M}_{\mathrm F}^2$. Hence, we get $\epsilon<\norm{M}_{\mathrm F}^2$. Now, $H(W)\leq \epsilon<\norm{M}_{\mathrm F}^2$ means $P=W_L \cdots W_1\neq0$ and hence $W_1,W_L\neq0$. Thus \Cref{lem:tangential-first-order} applies,
  with denominator at most $\beta$.

  \medskip
  \noindent\textbf{Regime I: $\norm{R_T}_{\mathrm F}\geq\eta\norm{R}_{\mathrm F}^{2-1/L}$.}
  Since $\norm{R}_{\mathrm F}^{1/L}\leq\eta\sigma_r/4$, we have $2\norm{R}_{\mathrm F}^2\leq\frac12\eta\sigma_r\norm{R}_{\mathrm F}^{2-1/L}$, and \Cref{lem:tangential-first-order} gives
  \[
    \norm{\nabla H}
    \geq\frac{\eta\sigma_r\norm{R}_{\mathrm F}^{2-1/L}-2\norm{R}_{\mathrm F}^2}{\beta}
    \geq\frac{\eta\sigma_r}{2\beta}\norm{R}_{\mathrm F}^{2-1/L}.
  \]

  \medskip
  \noindent\textbf{Regime II: $\norm{R_T}_{\mathrm F}<\eta\norm{R}_{\mathrm F}^{2-1/L}$.}
  In \eqref{eq:Q-normal-error}, $2^{2L-1}\eta\norm{R}_{\mathrm F}^{2L-1/L}\leq2^{2L-1}\eta\norm{R}_{\mathrm F}^{2L-1}$ bounds the first term. The $j$-th term in the sum has $\norm{R}_{\mathrm F}$-exponent
  \[
    \left(2-\frac1L\right)(j+1)+2L-2-2j
    =2L-\frac{j+1}{L}\geq2L-1,
    \qquad 1\leq j\leq L-1,
  \]
  with equality for $j=L-1$. Since $\norm{R}_{\mathrm F}\leq1$ and $\eta^j\leq1$, this term is at most $\eta\binom{L-1}{j}\norm{M}_{\mathrm F}^j\norm{R}_{\mathrm F}^{2L-1}$. Summing and using the definition of $\eta$ gives
  \[
    \begin{aligned}
      \norm{Q-Q_N}_{\mathrm F}
      &\leq\eta\bigl(2^{2L-1}+(1+\norm{M}_{\mathrm F})^{L-1}\bigr)
        \norm{R}_{\mathrm F}^{2L-1} \\
      &=\tfrac12(2\sqrt{m})^{-(2L-1)}\norm{R}_{\mathrm F}^{2L-1}.
    \end{aligned}
  \]
  On the other hand,
  \[
    \norm{R_N}_{\mathrm F}
    \geq\norm{R}_{\mathrm F}-\eta\norm{R}_{\mathrm F}^{2-1/L}\geq\norm{R}_{\mathrm F}/2.
  \]
  Since $\rank R_N\leq m$, its largest singular value satisfies
  \[
    \sigma_1(R_N)\geq\frac{\norm{R_N}_{\mathrm F}}{\sqrt m}
    \geq\frac{\norm{R}_{\mathrm F}}{2\sqrt m}.
  \]
  Consequently, $\sigma_1(Q_N)=\sigma_1(R_N)^{2L-1} \geq(\norm{R}_{\mathrm F}/(2\sqrt m))^{2L-1}$. The singular-value perturbation bound $\sigma_1(Q)\geq\sigma_1(Q_N)-\norm{Q-Q_N}_{\mathrm{op}}$, together with $\norm{Q-Q_N}_{\mathrm{op}}\leq\norm{Q-Q_N}_{\mathrm F}$, yields
  \[
    \sigma_1(Q)\geq\tfrac12\left(\frac{\norm{R}_{\mathrm F}}{2\sqrt m}\right)^{2L-1}.
  \]
  Applying \eqref{eq:gradient-from-Q}, we obtain
  \[
    \norm{\nabla H}
    \geq2\sqrt L\left(\frac12\right)^{1/L}
      (2\sqrt m)^{-(2-1/L)}\norm{R}_{\mathrm F}^{2-1/L}.
  \]
  In both regimes, the definition of $c$ gives $\norm{\nabla H}\geq c\norm{R}_{\mathrm F}^{2-1/L}=cH^{1-1/(2L)}$.
\end{proof}

\subsection{Tightness}
\label{subsec:tightness}

The exponent in \Cref{thm:gradient-inequality} is sharp, as shown in the constructive result that follows.

\begin{theorem}[Tightness]
\label{thm:tightness}
If $r<\min_i d_i$, there is a global minimizer $W^*$ of $H$ and a line $t\mapsto W(t)$ through $W^*=W(0)$ along which
\begin{equation}
\label{eq:curve}
H(W(t))=t^{2L}
\qquad\text{and}\qquad
\norm{\nabla H(W(t))}=2\sqrt{L}\,H(W(t))^{1-\frac1{2L}} .
\end{equation}
In particular no inequality $\norm{\nabla H}\ge cH^{\theta}$ with $\theta<1-\frac1{2L}$ holds on any neighborhood of~$W^*$.
\end{theorem}
 
\begin{proof}
We write $u_j$ and $v_j$ as the column vectors of the matrices $U$ and $V$ in the SVD of the target matrix $M = U\Sigma V^\top$, respectively. Since $d_i\ge r+1$, pick for each $i=0,\dots,L$ orthonormal vectors $e^{(i)}_1,\dots,e^{(i)}_{r+1}\in\reals^{d_i}$ with $e^{(0)}_j=v_j$ and $e^{(L)}_j=u_j$ for $j\le r$, and set
\[
W_i(t)\triangleq\sum_{j=1}^{r}\sigma_j^{1/L}\,e^{(i)}_j\big(e^{(i-1)}_j\big)^{\top}+t\,e^{(i)}_{r+1}\big(e^{(i-1)}_{r+1}\big)^{\top},\qquad i=1,\dots,L .
\]
By orthonormality, $W_i(t)$ maps $e^{(i-1)}_j\mapsto\sigma_j^{1/L}e^{(i)}_j$ for $j\le r$, $e^{(i-1)}_{r+1}\mapsto t\,e^{(i)}_{r+1}$, and kills the orthogonal complement; $W_i(t)^\top$ acts in the same way with the roles of $e^{(i)}$ and $e^{(i-1)}$ exchanged. Composing,
\[
P(W(t))=\sum_{j=1}^{r}\sigma_ju_jv_j^{\top}+t^{L}\,e^{(L)}_{r+1}\big(e^{(0)}_{r+1}\big)^{\top}=M+t^{L}\,e^{(L)}_{r+1}\big(e^{(0)}_{r+1}\big)^{\top},
\]
so $R=t^{L}e^{(L)}_{r+1}(e^{(0)}_{r+1})^{\top}$, $H(W(t))=t^{2L}$, and $W^*=W(0)$ is a global minimizer. Moreover
\[
\Lambda_i^{\top}e^{(L)}_{r+1}=t^{L-i}e^{(i)}_{r+1},
\qquad
\Gamma_i\,e^{(0)}_{r+1}=t^{\,i-1}e^{(i-1)}_{r+1},
\]
hence, by the gradient formula~\eqref{eq:gradient},
\[
\nabla_{W_i}H=2\Lambda_i^{\top}R\,\Gamma_i^{\top}
=2t^{L}\big(\Lambda_i^{\top}e^{(L)}_{r+1}\big)\big(\Gamma_i e^{(0)}_{r+1}\big)^{\top}
=2\,t^{2L-1}\,e^{(i)}_{r+1}\big(e^{(i-1)}_{r+1}\big)^{\top},
\]
a matrix of Frobenius norm $2|t|^{2L-1}$, for every $i$. Therefore $\norm{\nabla H(W(t))}=2\sqrt{L}\,|t|^{2L-1}=2\sqrt{L}\,(t^{2L})^{1-\frac1{2L}}$, which is \eqref{eq:curve}. Finally, if $\norm{\nabla H}\ge cH^{\theta}$ near $W^*$, then along the line $2\sqrt{L}\,|t|^{2L-1}\ge c\,|t|^{2L\theta}$ for small $t\ne0$, which forces $2L\theta\ge 2L-1$.
\end{proof}

\subsection{Extensions}
\label{subsec:consequences}

We can extend the uniform bound of \Cref{subsec:main-result} to more general loss functions and produce better bounds in certain scenarios.

\begin{corollary}
  \label{cor:power-loss-gradient-inequality}
  Let $q\geq1$ and $F(W)=\norm{P(W)-M}_{\mathrm F}^q=H(W)^{q/2}$. For every $W$ satisfying the hypotheses of \Cref{thm:gradient-inequality},
  \[
    \norm{\nabla F(W)}
    \geq\frac{qc}{2}\,F(W)^{1-\frac{1}{qL}}.
  \]
  For $q=1$, the estimate is asserted on $\{H>0\}$, where $F$ is smooth; it therefore gives the nonsmooth K{\L} property at every minimizer $W^*$ with $P(W^*)=M$, with exponent $1-1/L$.
\end{corollary}

\begin{proof}
  On $\{H>0\}$, the chain rule gives $\nabla F=\frac q2 H^{q/2-1}\nabla H$. Applying \Cref{thm:gradient-inequality}, we obtain, for $\eta$, $\epsilon$ and $c$ defined as before,
  \[
    \norm{\nabla F(W)} = \frac{q}{2} H(W)^{q/2-1} \norm{\nabla H(W)} \geq \frac{cq}{2} H(W)^{q/2-1+1-1/(2L)} = \frac{cq}{2} [H(W)^{q/2}]^{1-1/(qL)},
  \]
  for $W$ with $\norm{W_1}_{\mathrm{op}} \leq \beta$, $\norm{W_L}_{\mathrm{op}} \leq \beta$ and $H(W) \leq \epsilon$. When $q=1$, we fix $W^*$ with $P(W^*)=M$. The endpoint bounds and $H\leq\epsilon$ then hold in a neighborhood of $W^*$ by continuity. At points in this neighborhood with $F>F(W^*)=0$, $F$ is smooth, so its limiting subdifferential is $\{\nabla F\}$ and the same reasoning still applies.
\end{proof}

Despite its tightness, the exponent in \Cref{thm:gradient-inequality} need not be locally optimal. In particular, if any layer has width $r=\operatorname{rank}M$, the product $P$ has rank at most $r$. Near $M$, this rank constraint makes the normal residual $\mathcal O(\norm{R}_{\mathrm F}^2)$, so the tangential estimate gives exponent $1/2$.

\begin{corollary}
  \label{cor:full-rank-target}
  Suppose $r=\min_{0\leq i\leq L}d_i$ and $\beta>0$. If $\norm{W_1}_{\mathrm{op}},\norm{W_L}_{\mathrm{op}}\leq\beta$ and $0<H(W)\leq\sigma_r^2/16$, then
  \[
    \norm{\nabla H(W)}\geq\frac{\sigma_r}{4\beta}H(W)^{1/2}.
  \]
\end{corollary}

\begin{proof}
  We have that $\norm{R}_{\mathrm F}=\sqrt{H(W)}\leq\sigma_r/4$. In orthonormal bases extending the columns of $U \in \reals^{d_L\times r}$ and $V \in \reals^{d_0\times r}$ from the thin SVD of $M$ into $\widehat U \in \reals^{d_L\times d_L}$ and $\widehat V \in \reals^{d_0\times d_0}$ respectively, we write
  \[
    \widehat U\T M\widehat V =\begin{pmatrix}\Sigma&0\\0&0\end{pmatrix},
    \qquad \widehat U\T P\widehat V=\widehat U\T M\widehat V+\widehat U\T R\widehat V=\begin{pmatrix}\Sigma+A&B\\ C&D\end{pmatrix}.
  \]
  Since $\norm{A}_{\mathrm{op}}\leq\norm{R}_{\mathrm{op}}\leq\norm{R}_{\mathrm F}$, the smallest singular value of $\Sigma+A$ is at least $\sigma_r-\norm{R}_{\mathrm F}>0$. Block elimination with the invertible $r\times r$ block $\Sigma+A$ gives
  \[
    \rank P = r + \rank\bigl(D-C(\Sigma+A)^{-1}B\bigr) \leq r,
  \]
  where the last inequality follows from $r=\min_{0\leq i\leq L}d_i$. Thus the Schur complement vanishes and $D=C(\Sigma+A)^{-1}B$. Furthermore,
  \[
    \widehat U\T R_N \widehat V = \widehat U\T (I-UU^\top)R(I-VV^\top) \widehat V = \begin{pmatrix}0&0\\0&D\end{pmatrix},
  \]
  the left projector zeros the first block row of $R$ and the right projector zeros its first block column. Thus $R_N$ has only the lower-right block $D$ in these bases, and $\norm{R_N}_{\mathrm F}=\norm{D}_{\mathrm F}$, hence
  \[
    \norm{R_N}_{\mathrm F}=\norm{D}_{\mathrm F}
    \leq\frac{\norm{C}_{\mathrm F}\norm{B}_{\mathrm F}}{\sigma_r-\norm{R}_{\mathrm F}}
    \leq\frac{\norm{R}_{\mathrm F}^2}{\sigma_r-\norm{R}_{\mathrm F}}\leq\frac{\norm{R}_{\mathrm F}}{3}.
  \]
  By orthogonality,
  \[ 
    \norm{R_T}_{\mathrm F}^2=\norm{R}_{\mathrm F}^2-\norm{R_N}_{\mathrm F}^2
    \geq \tfrac89\norm{R}_{\mathrm F}^2.
  \]
  In particular, $\norm{R_T}_{\mathrm F}\geq\tfrac34\norm{R}_{\mathrm F}$. Since $\rank P=r>0$, both endpoint factors are nonzero. Applying \cref{lem:tangential-first-order} and using $\norm{R}_{\mathrm F}\leq\sigma_r/4$ gives
  \[
    \norm{\nabla H(W)}
    \geq\frac{\norm{R}_{\mathrm F}}{\beta}
      \left(\tfrac34\sigma_r-2\norm{R}_{\mathrm F}\right)
    \geq\frac{\sigma_r}{4\beta}H(W)^{1/2},
  \]
  which is the desired result.
\end{proof}

\section{Extension to Matrix Sensing}\label{sec:matrix-sensing}

We now extend the gradient inequality from direct matrix approximation to matrix sensing, where the loss measures the discrepancy between linear measurements of the product and the target. Under a restricted lower isometry assumption on the measurement operator, we obtain the same exponent $1-1/(2L)$, with explicit constants and a uniform small-loss region for bounded endpoint factors. 

\subsection{Setting}
Let $A_1,\dots,A_n\in\mathbb{R}^{d_L\times d_0}$ and define the linear operator $\mathcal{A}:\mathbb{R}^{d_L\times d_0}\to\mathbb{R}^n$, $\mathcal{A}(X)=(\langle A_j,X\rangle)_{j=1}^n$. We consider
\[
  \tilde H(W)\triangleq\sum_{j=1}^n\langle A_j,\,P(W)-M\rangle^2=\norm{\mathcal{A}(R)}^2,
  \qquad R=P(W)-M,
\]
with $P(W)=W_L\cdots W_1$, $W_i\in\mathbb{R}^{d_i\times d_{i-1}}$, and $M\neq 0$ with thin SVD given by $M=U\Sigma V\T$, $r=\rank M$, $\sigma_r=\sigma_r(M)$, $m=\min(d_0,d_L)$. We write
\[
  \tilde R\triangleq\mathcal{A}^*\mathcal{A}(R)=\sum_{j=1}^n\langle A_j,R\rangle A_j,
  \quad
  \lambda_{\max}\triangleq\norm{\mathcal{A}}_{\op}^2=\lambda_{\max}(\mathcal{A}^*\mathcal{A}),
  \quad
  s\triangleq\min(k+r,\,m),
\]
where $k\triangleq\min_{0\le i\le L}d_i$. As in~\eqref{eq:residual-decomposition}, we define the tangential and normal parts $\tilde R_T$, $\tilde R_N$ of the matrix $\tilde R$. Similarly to~\eqref{eq:tangential-residual-identities}, we have
\begin{equation}
  \label{eq:tilde-tangential-residual-identities}
  \tilde RM\T = \tilde R_TM\T, \qquad
  M\T \tilde R = M\T \tilde R_T, \qquad
  \norm{\tilde RV}_{\mathrm F} + \norm{U\T \tilde R}_{\mathrm F}
  \geq \norm{\tilde R_T}_{\mathrm F}.
\end{equation}
Note that $\tilde H=\langle R,\tilde R\rangle$, $\norm{\tilde R}_{\mathrm F}\le\lambda_{\max}\norm{R}_{\mathrm F}$, and $\rank R\le s$. For $i=1,\dots,L$, with $\Gamma_i=W_{i-1}\cdots W_1$ and $\Lambda_i=W_L\cdots W_{i+1}$,
\begin{equation}\label{eq:gradient-F}
  \nabla_{W_i}\tilde H(W)=2\,\Lambda_i\T\,\tilde R\,\Gamma_i\T,
  \qquad
  \norm{\nabla \tilde H(W)}^2=\sum_{i=1}^L\norm{\nabla_{W_i}\tilde H(W)}_{\mathrm F}^2 .
\end{equation}
We also assume a restricted lower isometry property on the operator $\mathcal{A}$. 
\begin{definition}
  \label{def:rli}
We say that $\mathcal{A}$ satisfies the restricted lower isometry property if there exists $\alpha>0$ such that
\[
  \norm{\mathcal{A}(X)}^2\ \ge\ \alpha\,\norm{X}_{\mathrm F}^2\qquad\text{for all } X\in\mathbb{R}^{d_L\times d_0}\text{ with }\rank X\le s.
\]
\end{definition}

Since $\rank R\le s$, \Cref{def:rli} and the definition of $\lambda_{\max}$ give, for every $W$,
\begin{equation}
  \label{eq:F-two-sided}
  \alpha\norm{R}_{\mathrm F}^2\le \tilde H(W)\le\lambda_{\max}\norm{R}_{\mathrm F}^2.
\end{equation}
In particular, $\tilde H(W)=0$ if and only if $P(W)=M$, and $\alpha\le\lambda_{\max}$.

When $k+r\ge m$, we have $s=m=\min (d_0,d_L)$, so the rank constraint in \Cref{def:rli} is vacuous and the property reduces to injectivity of $\mathcal{A}$.

For $L=2$, \Cref{def:rli} is the lower inequality of the $\delta$-RIP$_{k+r,\,k+r}$ condition of \citet[Section~4.4]{joszComputingKurdykaLojasiewiczExponents2026} for $g(A)=\norm{\mathcal{A}(A-M)}^2$, with $\alpha=(1-\delta)/2$. Note that the notation differs: the rank of $M$ and the inner width, which we denote by $r$ and $k$, are denoted by $s$ and $r$ in that work.
 
\subsection{Gradient and auxiliary lemmas}
 
\begin{lemma}\label{lem:endpoint}
If $W_1,W_L\neq 0$, then
\[
  \norm{\nabla \tilde H(W)}\ \ge\ \frac{\sigma_r\norm{\tilde R_T}_{\mathrm F}-2\norm{\tilde R}_{\mathrm F}\norm{R}_{\mathrm F}}{\max(\norm{W_1}_{\op},\norm{W_L}_{\op})}.
\]
\end{lemma}
 
\begin{lemma}\label{lem:product}
  For $W=(W_1,\ldots,W_L)$, we have
  \[
    (\tfrac12\nabla_{W_L}\tilde H(W))\cdots(\tfrac12\nabla_{W_1}\tilde H(W))
    =\tilde R\,(P\T\tilde R)^{L-1}\triangleq\tilde Q,
    \quad \text{and} \quad
    \norm{\nabla \tilde H(W)}\ \ge\ 2\sqrt{L}\,\sigma_1(\tilde Q)^{1/L}.
  \]
\end{lemma}
 
\begin{lemma}\label{lem:normal}
  Let $\tilde Q_N\triangleq\tilde R_N (R^\top\tilde R_N)^{L-1}$. Assuming $R\neq0$,
  \begin{equation}\label{eq:pert}
    \norm{\tilde Q-\tilde Q_N}_{\mathrm F}\ \le\ (2^L-1)\,\lambda_{\max}^{L-1}\norm{\tilde R_T}_{\mathrm F}\norm{R}_{\mathrm F}^{2L-2}
    +\sum_{j=1}^{L-1}\binom{L-1}{j}\norm{M}_{\mathrm F}^{\,j}\,\lambda_{\max}^{L-1-j}\,\norm{\tilde R_T}_{\mathrm F}^{\,j+1}\,\norm{R}_{\mathrm F}^{2L-2-2j},
  \end{equation}
  and
  \begin{equation}\label{eq:trace}
    \sigma_1(\tilde Q_N)\ \ge\ \frac{1}{\norm{R}_{\mathrm F}}\left(\frac{\tilde H(W)-\norm{R}_{\mathrm F}\norm{\tilde R_T}_{\mathrm F}}{s}\right)_+^{L}.
  \end{equation}
\end{lemma}

The proofs for \Cref{lem:endpoint,lem:product,lem:normal} follow largely the same schemes as \Cref{lem:tangential-first-order,lem:gradient-block-identity,lem:target-enters-Q} and are given in \Cref{app:prelim-proofs}.
 
\subsection{Main results}
 
\begin{theorem}\label{thm:matrix-sensing-main}
Suppose \Cref{def:rli} holds and let $\beta>0$. Define
\[
C_L\triangleq(2^L-2)\,\lambda_{\max}^{L-1}+(\lambda_{\max}+\norm{M}_{\mathrm F})^{L-1},
\qquad
\eta\triangleq\min\left\{1,\ \frac{\alpha}{2},\ \frac{1}{2C_L}\Big(\frac{\alpha}{2s}\Big)^{L}\right\},
\]
\[
\epsilon\triangleq\alpha\,\min\left\{1,\ \frac{\norm{M}_{\mathrm F}^2}{4},\ \Big(\frac{\sigma_r\eta}{4\lambda_{\max}}\Big)^{2L}\right\},
\qquad
c\triangleq\lambda_{\max}^{-\left(1-\frac{1}{2L}\right)}\min\left\{\frac{\sigma_r\eta}{2\beta},\ 2^{-\frac1L}\sqrt{L}\,\frac{\alpha}{s}\right\}.
\]
Then for every $W$ with $\norm{W_1}_{\op}\le\beta$, $\norm{W_L}_{\op}\le\beta$ and $\tilde H(W)\le\epsilon$,
\[
\norm{\nabla \tilde H(W)}\ \ge\ c\,\tilde H(W)^{1-\frac{1}{2L}}.
\]
\end{theorem}

\begin{proof}
  If $\tilde H(W)=0$, the claimed inequality is immediate. Otherwise, the restricted lower isometry property and the definition of $\epsilon$ give
  \[
    0<\norm{R}_{\mathrm F}^2\leq\frac{\tilde H(W)}{\alpha}
    \leq\min\left\{1,\ \frac{\norm{M}_{\mathrm F}^2}{4},
      \left(\frac{\sigma_r\eta}{4\lambda_{\max}}\right)^{2L}\right\}.
  \]
  In particular, $\norm{R}_{\mathrm F}\leq1$ and $\norm{R}_{\mathrm F}^{1/L}\leq\sigma_r\eta/(4\lambda_{\max})$. Since $\norm{R}_{\mathrm F}<\norm{M}_{\mathrm F}$, we have $P\neq0$ and hence $W_1,W_L\neq0$. Thus \Cref{lem:endpoint} applies, with denominator at most $\beta$.

  \medskip
  \noindent\textbf{Regime I: $\norm{\tilde R_T}_{\mathrm F}\geq\eta\norm{R}_{\mathrm F}^{2-1/L}$.}
  
  Using $\norm{\tilde R}_{\mathrm F}\leq\lambda_{\max}\norm{R}_{\mathrm F}$ and $2\lambda_{\max}\norm{R}_{\mathrm F}^2\leq\frac12\eta\sigma_r\norm{R}_{\mathrm F}^{2-1/L}$,
  \Cref{lem:endpoint} gives
  \[
    \norm{\nabla \tilde H(W)}
    \geq\frac{\eta\sigma_r\norm{R}_{\mathrm F}^{2-1/L}-2\lambda_{\max}\norm{R}_{\mathrm F}^2}{\beta}
    \geq\frac{\eta\sigma_r}{2\beta}\norm{R}_{\mathrm F}^{2-1/L}.
  \]

  \medskip
  \noindent\textbf{Regime II: $\norm{\tilde R_T}_{\mathrm F}<\eta\norm{R}_{\mathrm F}^{2-1/L}$.}
  
  In \eqref{eq:pert}, we get
  \[
      \norm{\tilde Q-\tilde Q_N}_{\mathrm F}\ \le\ (2^L-1)\,\lambda_{\max}^{L-1}\norm{\tilde R_T}_{\mathrm F}\norm{R}_{\mathrm F}^{2L-2}
    +\sum_{j=1}^{L-1}\binom{L-1}{j}\norm{M}_{\mathrm F}^{\,j}\,\lambda_{\max}^{L-1-j}\,\norm{\tilde R_T}_{\mathrm F}^{\,j+1}\,\norm{R}_{\mathrm F}^{2L-2-2j},
  \]
  the first term is at most $(2^L-1)\lambda_{\max}^{L-1}\eta\norm{R}_{\mathrm F}^{2L-1/L} \leq(2^L-1)\lambda_{\max}^{L-1}\eta\norm{R}_{\mathrm F}^{2L-1}$. The $j$th term in the sum has $\norm{R}_{\mathrm F}$-exponent
  \[
    \left(2-\frac1L\right)(j+1)+2L-2-2j
    =2L-\frac{j+1}{L}\geq2L-1,
    \qquad 1\leq j\leq L-1,
  \]
  with equality for $j=L-1$. Since $\norm{R}_{\mathrm F}\leq1$ and $\eta\leq1$, this term is at most
  \[
    \eta\binom{L-1}{j}\norm{M}_{\mathrm F}^j\lambda_{\max}^{L-1-j}\norm{R}_{\mathrm F}^{2L-1}.
  \]
  Summing and using the definitions of $C_L$ and $\eta$ gives
  \[
    \begin{aligned}
      \norm{\tilde Q-\tilde Q_N}_{\mathrm F}
      &\leq\eta\left((2^L-1)\lambda_{\max}^{L-1}
        +\sum_{j=1}^{L-1}\binom{L-1}{j}\norm{M}_{\mathrm F}^j\lambda_{\max}^{L-1-j}\right)
        \norm{R}_{\mathrm F}^{2L-1} \\
      &=\eta C_L\norm{R}_{\mathrm F}^{2L-1}
      \leq\frac12\left(\frac{\alpha}{2s}\right)^L\norm{R}_{\mathrm F}^{2L-1}.
    \end{aligned}
  \]
  On the other hand, $\eta\leq\alpha/2$ and $\norm{R}_{\mathrm F}\leq1$ imply
  \[
    \tilde H(W)-\norm{R}_{\mathrm F}\norm{\tilde R_T}_{\mathrm F}
    \geq\alpha\norm{R}_{\mathrm F}^2-\eta\norm{R}_{\mathrm F}^{3-1/L}
    \geq\frac{\alpha}{2}\norm{R}_{\mathrm F}^2 > 0.
  \]
  Therefore, \eqref{eq:trace} yields
  \[
    \sigma_1(\tilde Q_N)
    \geq\frac{1}{\norm{R}_{\mathrm F}}
      \left(\frac{\alpha\norm{R}_{\mathrm F}^2}{2s}\right)^L
    =\left(\frac{\alpha}{2s}\right)^L\norm{R}_{\mathrm F}^{2L-1}.
  \]
  The singular-value perturbation bound, together with $\norm{\tilde Q-\tilde Q_N}_{\mathrm{op}}\leq\norm{\tilde Q-\tilde Q_N}_{\mathrm F}$, now gives
  \[
    \sigma_1(\tilde Q)
    \geq\sigma_1(\tilde Q_N)-\norm{\tilde Q-\tilde Q_N}_{\mathrm{op}}
    \geq\frac12\left(\frac{\alpha}{2s}\right)^L\norm{R}_{\mathrm F}^{2L-1}.
  \]
  Applying \Cref{lem:product}, we obtain
  \[
    \norm{\nabla \tilde H(W)}
    \geq2\sqrt L\left(\frac12\right)^{1/L}\frac{\alpha}{2s}
      \norm{R}_{\mathrm F}^{2-1/L}
    =2^{-1/L}\sqrt L\,\frac{\alpha}{s}\norm{R}_{\mathrm F}^{2-1/L}.
  \]
  In both regimes, using $\tilde H(W)\leq\lambda_{\max}\norm{R}_{\mathrm F}^2$ and the definition of $c$, we conclude that
  \[
    \norm{\nabla \tilde H(W)}
    \geq\min\left\{\frac{\sigma_r\eta}{2\beta},
      2^{-1/L}\sqrt L\,\frac{\alpha}{s}\right\}\norm{R}_{\mathrm F}^{2-1/L}
    \geq c\,\tilde H(W)^{1-1/(2L)}.
  \]
  which is the desired result.
\end{proof}
 
\begin{corollary}\label{cor:powers}
Let $q\ge1$ and $\tilde H_q(W)\triangleq\norm{\mathcal{A}(P(W)-M)}^{q}=\tilde H(W)^{q/2}$. Under the hypotheses of
\Cref{thm:matrix-sensing-main}, for every $W$ with $\tilde H(W)>0$,
\[
\norm{\nabla \tilde H_q(W)}\ \ge\ \frac{qc}{2}\,\tilde H_q(W)^{1-\frac{1}{qL}} .
\]
\end{corollary}
The proof is identical to \Cref{cor:power-loss-gradient-inequality}'s.

\section{Numerical Experiments}\label{sec:numerical-experiments}

We investigate empirically whether the worst-case exponent in \Cref{thm:gradient-inequality}, and the associated convergence-rate bound, are attained along trajectories generated by constant-step GD or block SGD. We contrast rank-deficient targets, for which the worst-case bounds allow depth-dependent polynomial decay, with full-rank targets, for which \Cref{cor:full-rank-target} predicts linear convergence. Comparing GD and SGD from the same initial factors also allows us to examine whether different algorithms lead to different fitted K{\L} exponents and convergence speeds for a fixed target.

On each run we fit the slope $\widehat\theta$ of $\log\norm{\nabla H}$ against $\log H$, and compare it with the reference exponent $1-1/(2L)$. For $\theta\in(1/2,1)$, letting $W^{(k)}$ denote the output of GD with a constant step size after $k$ iterations, a K{\L} inequality with exponent $\theta$ also gives $H(W^{(k)})=O(k^{-1/(2\theta-1)})$ \citep[Theorem 4]{frankel2015splitting}. When the K{\L} inequality and rate bound are attained along a trajectory, we therefore expect
\[
  \widehat\theta=1-\frac{1}{2L}
  \qquad\text{and}\qquad
  H(W^{(k)})\approx C k^{p},\quad p=-\frac{L}{L-1},
\]
in the worst case, where $k$ denotes iterations. For full-rank targets, \Cref{cor:full-rank-target} gives exponent $1/2$ and the corresponding GD rate is linear. For SGD, our unbiased block stochastic gradient $g$ satisfies the strong growth condition with $\rho=L$:
\[
    \mathbb E[\norm{g}^2\mid W] = \rho\norm{\nabla H(W)}^2
\]
Specializing the expected-gap recursion of \citet[Lemma~1]{fatkhullinSharpAnalysisStochastic2022} to this condition gives the same power $O(k^{-1/(2\theta-1)})$ for $\mathbb E [H(W^{(k)})]$, and linear expected-gap decay at $\theta=1/2$ \citep[Theorem~4]{vaswaniFastFasterConvergence2019}. These SGD convergence rates require uniform smoothness and K{\L} constants along the trajectory and a suitable constant step; these conditions are discussed in \Cref{app:step-calibration}. Changing to block-gradient oracle calls changes the rate constants at fixed depth.

\subsection{Setup}
\label{sec:experiments-setup}

All factors are square, $d_0=\cdots=d_L=4$, the depth ranges over $L=2,\ldots,6$, and $H(W)=\norm{W_L\cdots W_1-M}_{\mathrm F}^2$. Targets are $M=U\diag(s)V^{\top}$ with $U,V$ independent Haar-distributed orthogonal matrices. We use $s=(1,\frac12,0,0)$ for rank-deficient targets and $s=(1,\frac56,\frac23,\frac12)$ for full-rank targets, so that $\sigma_r(M)=1/2$ in both cases. The matrices $U,V$ are fixed throughout, thus there is one fixed target per rank, shared across all depths, initializations, scales, methods and run seeds. Every experiment is run over ten seeds. The run seeds control initialization perturbations and stochastic block sampling. We call the factors $W_1,\ldots,W_L$ \emph{balanced} if $W_{i+1}^\top W_{i+1}=W_iW_i^\top$ for every $i=1,\ldots,L-1$ \citep[see, \eg][Theorem 1]{aroraOptimizationDeepNetworks2018}.

\subsubsection{Initializations.} We compare three schemes.
\begin{itemize}
  \item \emph{Balanced.} We take balanced factors of a slightly perturbed target, then add a dense Gaussian perturbation of total Frobenius norm $0.01$. The product starts close to $M$: the relative residual $\norm{R}_{\mathrm F}/\norm{M}_{\mathrm F}$ is about $0.16$ at rank two and $0.10$ at full rank. The full construction is given in \Cref{app:experimental-protocol}.
  \item \emph{Residual.} $W_i^{(0)}=I+\sigma G_i$ with independent standard Gaussian entries in $G_i$ and scales up to $0.3$. For $\sigma=0$ every factor is the identity. The product then starts far from $M$ (relative residual about $1.67$ at rank two).
  \item \emph{Gaussian.} $W_i^{(0)}=\sigma G_i$ (\Cref{app:additional-numerical-results}).
\end{itemize}
The balanced scheme and the residual scheme with $\sigma=0$ satisfy $W_{i+1}^{\top} W_{i+1}=W_iW_i^{\top}$, up to the Gaussian perturbation for the balanced scheme and exactly for the $\sigma=0$ residual initialization.

\subsubsection{Methods.} GD updates every block, $W^{(k+1)}=W^{(k)}-\eta_{\mathrm{GD}}\nabla H(W^{(k)})$. Block SGD samples $i_k$ uniformly in $\{1,\ldots,L\}$ and updates only $W_{i_k}\leftarrow W_{i_k}-L\eta_{\mathrm{SGD}}\nabla_{W_{i_k}}H(W^{(k)})$. The block stochastic gradient $g_i=(0,\ldots,L\nabla_{W_i}H,\ldots,0)$ satisfies
\[
  \mathbb E[g_i\mid W]=\nabla H(W),\qquad
  \mathbb E[\norm{g_i}^2\mid W]=L\norm{\nabla H(W)}^2,
\]
so its strong growth parameter is exactly $\rho=L$. The learning rates are defined in \Cref{app:step-calibration}.

A GD iteration costs $L$ calls and an SGD iteration costs one. Balanced runs use $10^4$ calls. For the other schemes, budgets depend on rank and depth, ranging from $10^3$ to $10^{10}$ calls; \Cref{tab:sweeps} lists the scales and budgets. The full gradient \eqref{eq:gradient} is evaluated at saved checkpoints to measure $\norm{\nabla H}$ and estimate the K{\L} slope $\widehat\theta$ for comparison with the theoretical exponent. These diagnostic evaluations are not charged to the training budget.

\subsubsection{Estimators.} For each run, $\widehat\theta$ is the ordinary least-squares slope of $\log\norm{\nabla H}$ on $\log H$ over a late window spanning at least one decade of objective gaps. The rate exponent $\widehat p$ is the slope of $\log H$ on $\log k$ over the last eligible decade of oracle calls; for full-rank targets we report instead the linear rate $\widehat\lambda$ from $\log H=b-\lambda k$. Here $k$ counts oracle calls. Window selection and numerical eligibility rules are specified in \Cref{app:experimental-protocol}. We report seed means and sample standard deviations. A cell is defined by initialization, depth, rank, scale and method.

\subsection{Results}
\label{sec:experiments-results}

\subsubsection{Rank-deficient targets} 
\begin{figure}[ht]
  \centering
  \begin{subfigure}[t]{0.49\textwidth}
    \centering
\definecolor{convergence1}{HTML}{3B528B}
\definecolor{convergence2}{HTML}{21918C}
\definecolor{convergence3}{HTML}{5EC962}
\definecolor{convergence4}{HTML}{B48A00}
\definecolor{convergence5}{HTML}{9B3A78}
\definecolor{convergence6}{HTML}{D95F02}
\providecommand{\pgflegendfont}{\scriptsize}
\begin{tikzpicture}
\begin{axis}[
width=\textwidth,height=0.8\textwidth,
xlabel={block-gradient oracle calls},ylabel={objective gap $H$},
xmode=log,
ymode=log,
xmin=1.199752864,xmax=16670.09982,
ymin=4.417165407e-08,ymax=0.05346763424,
grid=major,grid style={gray!20},tick label style={font=\small},label style={font=\small},title style={font=\small},
legend pos=south west, legend cell align=left, legend style={font=\pgflegendfont, draw=none, fill=none},
unbounded coords=jump]
\addplot[fill=convergence1,fill opacity=.12,draw=none,forget plot] coordinates {(2,0.02312964656) (4,0.01888245741) (8,0.01494791818) (14,0.01175658132) (20,0.009622147484) (30,0.007209612863) (46,0.004900337147) (68,0.003185756775) (102,0.001890134232) (136,0.001251124603) (186,0.0007713015583) (374,0.0002364738347) (934,4.354869203e-05) (2210,8.090754995e-06) (3590,3.017590158e-06) (5236,1.362052209e-06) (7236,6.690201445e-07) (8506,4.628625612e-07) (10000,3.169652092e-07) (10000,9.354397905e-08) (8506,1.670051272e-07) (7236,2.825173303e-07) (5236,7.15007945e-07) (3590,1.822687266e-06) (2210,5.298951285e-06) (934,2.990999238e-05) (374,0.000167311981) (186,0.0005642831815) (136,0.0009338886588) (102,0.001441321682) (68,0.002513660696) (46,0.004007004678) (30,0.006129649165) (20,0.008457293411) (14,0.01058418691) (8,0.01381737713) (4,0.01787999293) (2,0.02242553068) } -- cycle;
\addplot[color=convergence1,line width=.95pt,mark=none,forget plot] coordinates {(nan,nan) (2,0.02277758862) (4,0.01838122517) (8,0.01438264766) (14,0.01117038411) (20,0.009039720447) (30,0.006669631014) (42,0.004889556376) (62,0.003187616243) (92,0.001922462482) (154,0.000902042894) (270,0.0003579060254) (544,0.0001019717415) (1158,2.422980104e-05) (2332,5.997960428e-06) (4000,1.910586616e-06) (6496,6.212325602e-07) (10000,2.052545941e-07) };
\addplot[fill=convergence2,fill opacity=.12,draw=none,forget plot] coordinates {(3,0.02426463774) (18,0.01645411952) (27,0.01473193742) (36,0.01337374907) (51,0.01157670635) (75,0.009452379443) (108,0.007440568556) (153,0.005656255216) (219,0.00407425107) (321,0.002739175505) (483,0.001710529795) (768,0.000956472886) (1284,0.0004810910925) (2256,0.0002186053181) (9999,2.488532214e-05) (9999,1.701711211e-05) (2256,0.000151587162) (1284,0.0003378750637) (768,0.0006840250131) (483,0.001252238902) (321,0.002059969623) (219,0.003158364793) (153,0.004527162927) (108,0.006153296303) (75,0.008086464555) (51,0.01023426368) (36,0.01212036514) (27,0.0135724817) (18,0.01542181274) (3,0.02378746143) } -- cycle;
\addplot[color=convergence2,line width=.95pt,mark=none,forget plot] coordinates {(nan,nan) (3,0.02402604959) (18,0.01593796613) (33,0.01318421097) (48,0.01123496982) (69,0.009232790859) (99,0.00725507596) (144,0.005371174088) (207,0.003827000386) (306,0.00253189997) (459,0.001576677011) (729,0.0008782782063) (1218,0.0004404224517) (2142,0.0001993317909) (9999,2.095121713e-05) };
\addplot[fill=convergence3,fill opacity=.12,draw=none,forget plot] coordinates {(4,0.02473776203) (28,0.01723156229) (52,0.01490209671) (76,0.0131977852) (108,0.01143026111) (156,0.009460098827) (224,0.007528197725) (320,0.005763579048) (464,0.004182788246) (688,0.002854199434) (1024,0.001869631942) (1600,0.001122981811) (2628,0.0006171606131) (10000,0.0001121796852) (10000,7.671832969e-05) (2628,0.0004305537067) (1600,0.0007957976589) (1024,0.001351940886) (688,0.002113573551) (464,0.003188930388) (320,0.004536297373) (224,0.006124790892) (156,0.007964199582) (108,0.009946353779) (76,0.01180963277) (52,0.01366121258) (28,0.01620802217) (4,0.02399157026) } -- cycle;
\addplot[color=convergence3,line width=.95pt,mark=none,forget plot] coordinates {(nan,nan) (4,0.02436466614) (28,0.01671979223) (52,0.01428165464) (76,0.01250370898) (108,0.01068830745) (152,0.008851465556) (208,0.007201279679) (300,0.0054354154) (440,0.003875602753) (656,0.002610419432) (976,0.001699952735) (1524,0.001016547771) (2628,0.0005238571599) (10000,9.444900744e-05) };
\addplot[fill=convergence4,fill opacity=.12,draw=none,forget plot] coordinates {(5,0.02504152692) (10,0.02194053248) (35,0.01794438027) (65,0.01588569508) (95,0.01436903016) (130,0.01293825523) (180,0.01130476025) (250,0.009567340628) (365,0.007579473675) (530,0.005772606475) (780,0.004174168891) (1150,0.002901524524) (1770,0.00186754759) (2865,0.001102661246) (10000,0.000253712446) (10000,0.0001740666884) (2865,0.0007760073696) (1770,0.001339981707) (1150,0.002132090265) (780,0.003151755577) (530,0.004500339083) (365,0.006114527224) (250,0.008000233204) (180,0.009742994968) (130,0.0114608177) (95,0.01302059138) (65,0.01470484285) (35,0.01696956666) (10,0.02104130329) (5,0.02428760873) } -- cycle;
\addplot[color=convergence4,line width=.95pt,mark=none,forget plot] coordinates {(nan,nan) (5,0.02466456782) (10,0.02149091788) (40,0.01702936233) (70,0.01500109501) (100,0.0134604341) (140,0.0118267693) (195,0.01010074133) (270,0.008379647943) (385,0.006587643036) (560,0.004906616244) (820,0.003496616373) (1205,0.002400647907) (1855,0.001524330046) (3005,0.0008895807511) (10000,0.0002138895672) };
\addplot[fill=convergence5,fill opacity=.12,draw=none,forget plot] coordinates {(6,0.02524752386) (18,0.02064428115) (48,0.01789427967) (84,0.01613939546) (120,0.01480635704) (162,0.01352172231) (222,0.01201967665) (300,0.01047917865) (432,0.008571079035) (624,0.006726171813) (912,0.005030651017) (1326,0.003642929207) (2028,0.00243384679) (3240,0.001505280913) (9996,0.0004305578584) (9996,0.0002963696897) (3240,0.001066192767) (2028,0.001761912601) (1326,0.002707988844) (912,0.003848597609) (624,0.005321020907) (432,0.007022113327) (300,0.008891399682) (222,0.01048330575) (162,0.01210559394) (120,0.01353986878) (84,0.01504970093) (48,0.01700844886) (18,0.01981368479) (6,0.02444353254) } -- cycle;
\addplot[color=convergence5,line width=.95pt,mark=none,forget plot] coordinates {(nan,nan) (6,0.0248455282) (18,0.02022898297) (54,0.01709144085) (90,0.0153358945) (126,0.01396206218) (180,0.01230429597) (246,0.0107221089) (330,0.009186083371) (462,0.007459471649) (654,0.005812406807) (954,0.004271433732) (1392,0.003033616059) (2124,0.002001611573) (3240,0.00128573684) (9996,0.000363463774) };
\addlegendimage{color=convergence1,line width=.95pt,mark=none}
\addlegendentry{$L=2$: $\widehat p=-2.217$}
\addlegendimage{color=convergence2,line width=.95pt,mark=none}
\addlegendentry{$L=3$: $\widehat p=-1.446$}
\addlegendimage{color=convergence3,line width=.95pt,mark=none}
\addlegendentry{$L=4$: $\widehat p=-1.251$}
\addlegendimage{color=convergence4,line width=.95pt,mark=none}
\addlegendentry{$L=5$: $\widehat p=-1.142$}
\addlegendimage{color=convergence5,line width=.95pt,mark=none}
\addlegendentry{$L=6$: $\widehat p=-1.062$}
\end{axis}
\end{tikzpicture}
  \end{subfigure}\hfill
  \begin{subfigure}[t]{0.49\textwidth}
    \centering
    \input{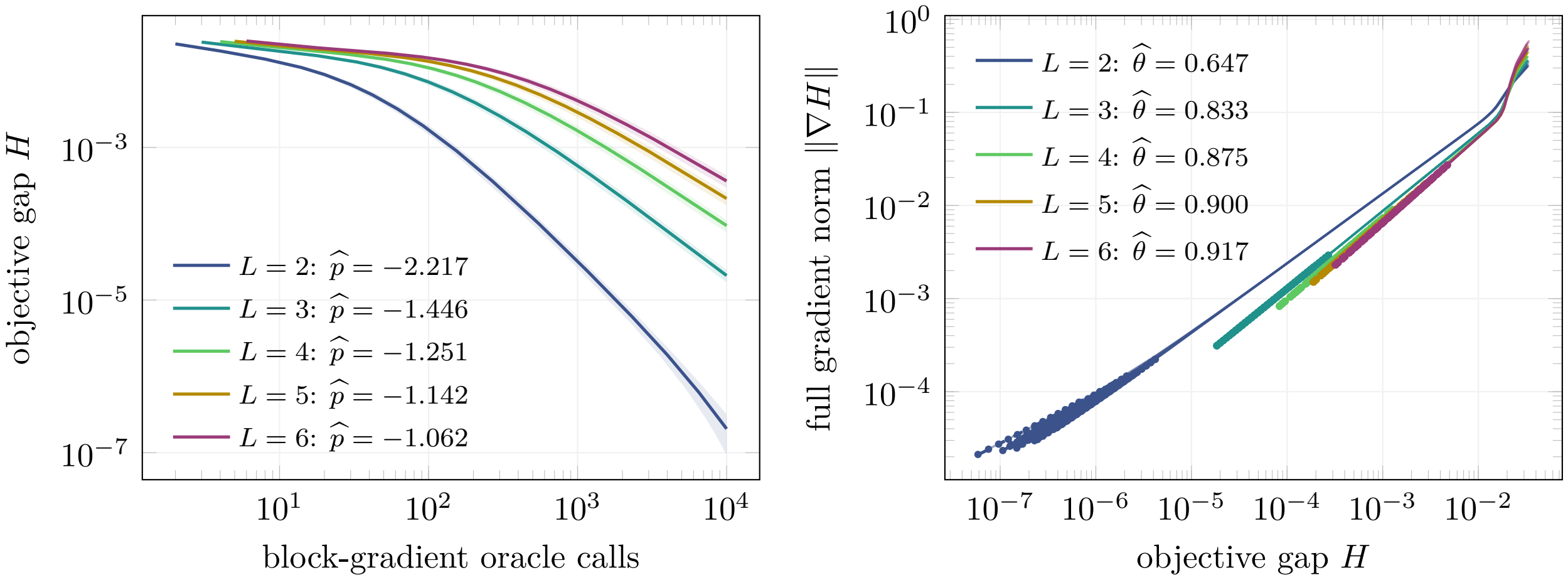}
  \end{subfigure}
  \caption{Balanced initialization, rank-two targets, GD, ten seeds per depth. {\bf Left:} Seed mean of objective $H$ against oracle calls, shaded by one standard deviation. The legend gives the mean rate exponent $\widehat p$ over the last decade of calls. {\bf Right:} Gradient norm $\norm{\nabla H}$ against objective $H$ for each seed. Markers show the fitting windows. The legend gives the mean slope $\widehat\theta$, to be compared with $1-1/(2L)=0.750$, $0.833$, $0.875$, $0.900$, $0.917$.}
  \label{fig:balanced-rank2}
\end{figure}

\Cref{tab:rank2-exponents,fig:balanced-rank2} compare near-balanced trajectories with the exponent of \Cref{thm:gradient-inequality}.
\begin{itemize}[leftmargin=*]
  \item With balanced initialization and $L\geq3$, the mean slopes match $1-1/(2L)$ to three decimals for GD and to within $0.018$ for SGD, with a standard deviation at most $0.011$.
  \item Residual GD from the identity ($\sigma=0$) gives $\widehat\theta=0.874$, $0.900$, $0.917$ for $L=4,5,6$, close to the reference values $0.875$, $0.900$, $0.917$.
  \item Finite-window rates can differ from the limiting prediction: even for $(a+bk)^{-1/(2\theta-1)}$, the local log--log slope tends to the predicted exponent only as $k\to\infty$.
\end{itemize}
At $L=2$, balanced initialization gives better slopes. Identity-initialized residual GD also gives $\widehat\theta=0.500$, with a steep finite-window log--log rate $\widehat p=-12.863$; such a rate fit alone does not establish exponential convergence. At $L=3$, its fitted slope $0.856$ slightly exceeds the asymptotic reference $0.833$, with $\widehat p=-1.772$.

\begin{table}[ht]
  \centering
  \small
  \setlength{\tabcolsep}{4pt}
    \caption{Rank-deficient targets: fitted K{\L} slope $\widehat\theta$ and rate exponent $\widehat p$ (seed mean $\pm$ sample standard deviation), against $1-\frac{1}{2L}$ and $-\frac{L}{L-1}$ respectively. Residual GD uses $\sigma=0$ (all factors equal to the identity). Balanced runs use $10^4$ oracle calls; residual budgets are $10^6$, $10^7$, $10^7$, $10^7$, $10^8$ for $L=2,\ldots,6$.}
\begin{tabular}{@{}c cccc ccc@{}}
\toprule
 & \multicolumn{4}{c}{K{\L} slope $\widehat\theta$} & \multicolumn{3}{c}{rate exponent $\widehat p$} \\
\cmidrule(lr){2-5}\cmidrule(l){6-8}
$L$ & $1-\frac{1}{2L}$ & balanced GD & balanced SGD & residual GD & $-\frac{L}{L-1}$ & balanced GD & residual GD \\
\midrule
2 & 0.750 & $0.647$\,{\scriptsize$\pm0.062$} & $0.532$\,{\scriptsize$\pm0.063$} & $0.500$\,{\scriptsize$\pm0.000$} & $-2.000$ & $-2.217$\,{\scriptsize$\pm0.180$} & $-12.863$\,{\scriptsize$\pm0.000$} \\
3 & 0.833 & $0.833$\,{\scriptsize$\pm0.000$} & $0.816$\,{\scriptsize$\pm0.010$} & $0.856$\,{\scriptsize$\pm0.000$} & $-1.500$ & $-1.446$\,{\scriptsize$\pm0.006$} & $-1.772$\,{\scriptsize$\pm0.000$} \\
4 & 0.875 & $0.875$\,{\scriptsize$\pm0.000$} & $0.873$\,{\scriptsize$\pm0.001$} & $0.874$\,{\scriptsize$\pm0.000$} & $-1.333$ & $-1.251$\,{\scriptsize$\pm0.010$} & $-1.335$\,{\scriptsize$\pm0.000$} \\
5 & 0.900 & $0.900$\,{\scriptsize$\pm0.000$} & $0.900$\,{\scriptsize$\pm0.000$} & $0.900$\,{\scriptsize$\pm0.000$} & $-1.250$ & $-1.142$\,{\scriptsize$\pm0.014$} & $-1.250$\,{\scriptsize$\pm0.000$} \\
6 & 0.917 & $0.917$\,{\scriptsize$\pm0.000$} & $0.917$\,{\scriptsize$\pm0.000$} & $0.917$\,{\scriptsize$\pm0.000$} & $-1.200$ & $-1.062$\,{\scriptsize$\pm0.018$} & $-1.200$\,{\scriptsize$\pm0.000$} \\
\bottomrule
\end{tabular}

  \label{tab:rank2-exponents}
\end{table}

\subsubsection{Full-rank targets} 
\begin{figure}[ht!]
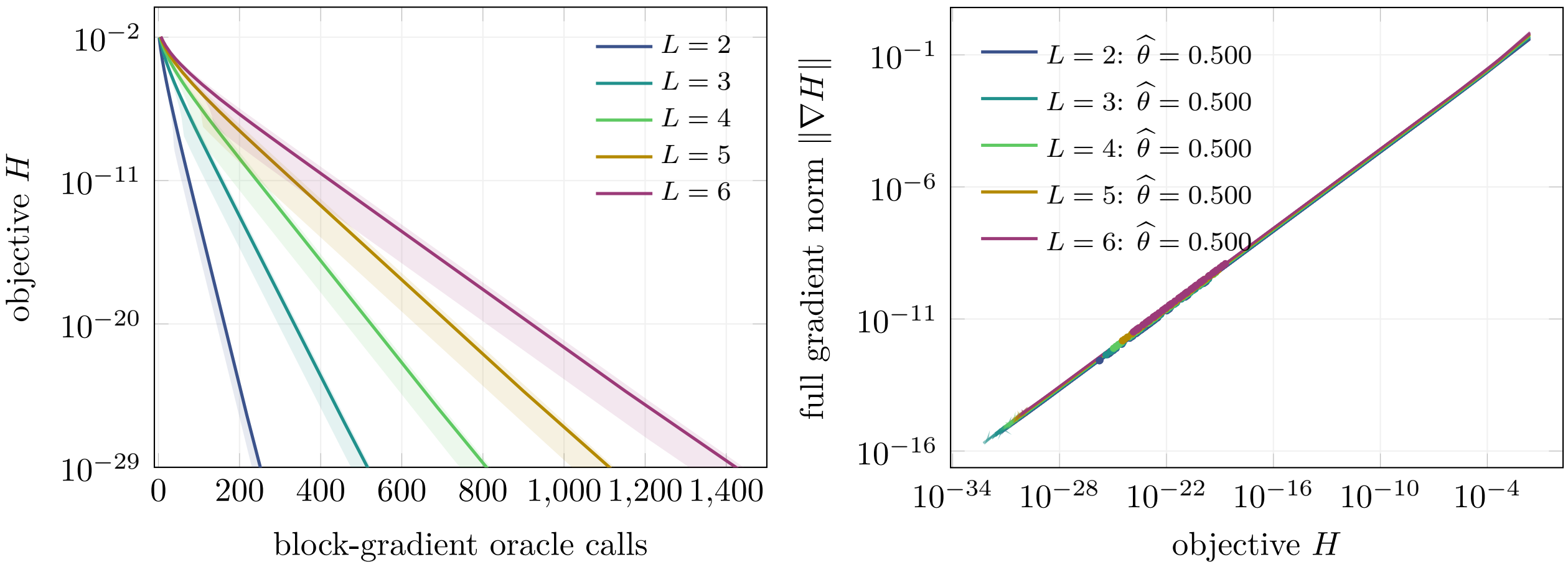

  \centering
  \begin{subfigure}[t]{0.49\textwidth}
    \centering
    \input{figures/balanced_rank4_gd_gap.tikz}
  \end{subfigure}\hfill
  \begin{subfigure}[t]{0.49\textwidth}
    \centering
    \input{figures/balanced_rank4_gd_kl.tikz}
  \end{subfigure}
  \caption{Balanced initialization, full-rank targets, GD, ten run seeds per depth and one fixed target. {\bf Left:} Seed mean of objective $H$ against oracle calls, shaded by one standard deviation. {\bf Right:} Gradient norm $\norm{\nabla H}$ against objective $H$ for each seed. Markers show the fitting windows. Mean slopes equal $1/2$ to the displayed precision, in agreement with \Cref{cor:full-rank-target}.}
  \label{fig:full-rank}
\end{figure}

Mean slopes range from $0.49995$ to $0.50052$, with seed standard deviations at most $0.0016$, in agreement with \Cref{cor:full-rank-target}. Their objective values exhibit linear decay over the fitted windows (\Cref{fig:full-rank,tab:full-rank-summary}).

Although all full-rank runs exhibit linear convergence, their decay rates need not coincide: \Cref{cor:full-rank-target} fixes the K{\L} exponent at $1/2$ while the contraction factor depends on the gradient-inequality constant and the chosen learning rate. The calibration in \Cref{app:step-calibration} includes an explicit dependence on depth. Moreover, \Cref{fig:full-rank} reports block-gradient oracle calls, and each GD iteration requires $L$ such calls. Thus, increasing depth can increase the number of calls needed to reach a given accuracy without changing the convergence regime.

\subsubsection{Dependence on initialization and update scheme} 
\begin{figure}[ht!]
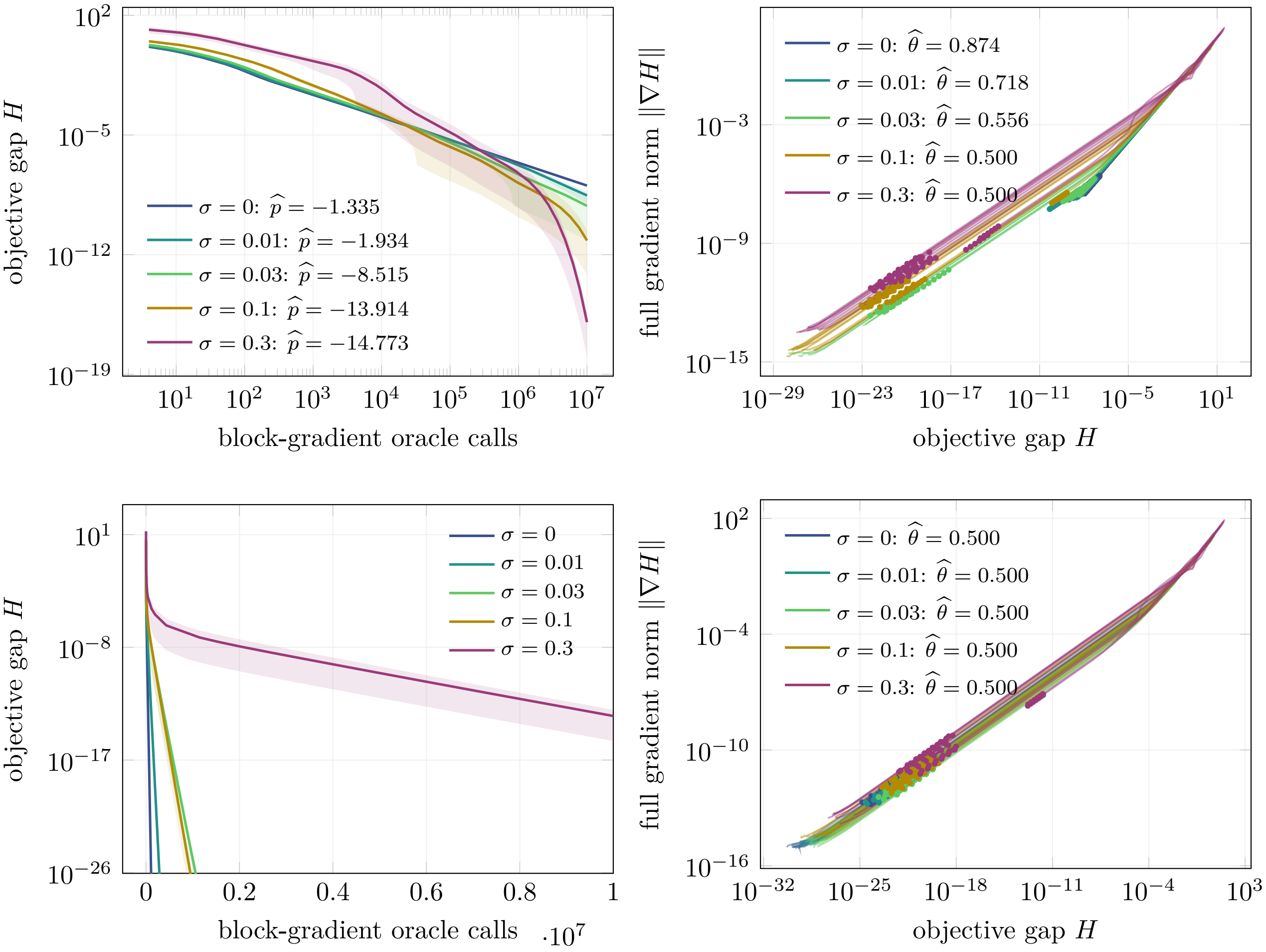

  \centering
  \begin{subfigure}[t]{0.49\textwidth}
    \centering
\definecolor{convergence1}{HTML}{3B528B}
\definecolor{convergence2}{HTML}{21918C}
\definecolor{convergence3}{HTML}{5EC962}
\definecolor{convergence4}{HTML}{B48A00}
\definecolor{convergence5}{HTML}{9B3A78}
\definecolor{convergence6}{HTML}{D95F02}
\providecommand{\pgflegendfont}{\scriptsize}
\begin{tikzpicture}
\begin{axis}[
width=\textwidth,height=0.8\textwidth,
xlabel={block-gradient oracle calls},ylabel={objective gap $H$},
xmode=log,
ymode=log,
xmin=1.652660285,xmax=24203401.24,
ymin=7.845867194e-20,ymax=291.5131525,
grid=major,grid style={gray!20},tick label style={font=\small},label style={font=\small},title style={font=\small},
legend pos=south west, legend cell align=left, legend style={font=\pgflegendfont, draw=none, fill=none},
unbounded coords=jump]
\addplot[fill=convergence1,fill opacity=.12,draw=none,forget plot] coordinates {(4,1.456873024) (8,0.9296811954) (12,0.6697336369) (24,0.343966778) (52,0.1426956275) (80,0.07844931264) (164,0.02453047671) (240,0.01413567933) (3940,0.000378013052) (10000000,1.099557755e-08) (10000000,1.099557755e-08) (3940,0.000378013052) (240,0.01413567933) (164,0.02453047671) (80,0.07844931264) (52,0.1426956275) (24,0.343966778) (12,0.6697336369) (8,0.9296811954) (4,1.456873024) } -- cycle;
\addplot[color=convergence1,line width=.95pt,mark=none,forget plot] coordinates {(nan,nan) (4,1.456873024) (8,0.9296811954) (12,0.6697336369) (24,0.343966778) (52,0.1426956275) (80,0.07844931264) (164,0.02453047671) (240,0.01413567933) (3940,0.000378013052) (10000000,1.099557755e-08) };
\addplot[fill=convergence2,fill opacity=.12,draw=none,forget plot] coordinates {(4,1.62331895) (8,1.052061297) (12,0.7643163011) (24,0.3966890207) (52,0.1670853952) (88,0.08190639255) (180,0.02570338967) (264,0.01465647071) (5456,0.0002835823807) (71532,8.98093616e-06) (461196,6.734999835e-07) (1087564,1.849469625e-07) (1965172,7.315029302e-08) (3767388,2.534809428e-08) (6609036,9.905933529e-09) (10000000,4.887822422e-09) (10000000,9.169684106e-10) (6609036,2.614506334e-09) (3767388,9.343842522e-09) (1965172,3.639273526e-08) (1087564,1.139878485e-07) (461196,4.820345922e-07) (71532,7.949230352e-06) (5456,0.0002719839624) (264,0.0141000022) (180,0.02457952748) (88,0.07861594471) (52,0.1615310153) (24,0.3826998011) (12,0.7363079458) (8,1.013807572) (4,1.565944243) } -- cycle;
\addplot[color=convergence2,line width=.95pt,mark=none,forget plot] coordinates {(nan,nan) (4,1.594631596) (8,1.032934434) (16,0.580628821) (36,0.252258925) (68,0.1162475695) (248,0.01566177945) (1720,0.001282032351) (14916,7.210198843e-05) (80520,7.177743302e-06) (313956,1.02432146e-06) (697824,3.054286545e-07) (1419320,9.57487139e-08) (10000000,2.902395416e-09) };
\addplot[fill=convergence3,fill opacity=.12,draw=none,forget plot] coordinates {(4,1.971281391) (8,1.323306597) (16,0.7692004538) (32,0.3889375108) (68,0.1638487296) (112,0.08286367618) (220,0.02769886989) (332,0.01491954524) (1484,0.002095225884) (5140,0.0003962685216) (20652,5.631601126e-05) (43260,1.857805458e-05) (90632,5.856200882e-06) (201448,1.560176252e-06) (323384,6.91705279e-07) (461196,3.743663795e-07) (601880,2.372962611e-07) (718776,1.75853423e-07) (785480,1.516355533e-07) (833352,1.374679122e-07) (858376,1.309154746e-07) (4499080,9.037592061e-09) (10000000,2.244204657e-09) (10000000,7.130055355e-12) (4499080,3.491400956e-11) (858376,6.534415006e-10) (833352,8.610848203e-10) (785480,3.415139408e-09) (718776,8.336159693e-09) (601880,2.322791822e-08) (461196,6.425929774e-08) (323384,1.802431164e-07) (201448,5.591799e-07) (90632,2.884351702e-06) (43260,1.172217878e-05) (20652,3.979410074e-05) (5140,0.0003241705399) (1484,0.001855216866) (332,0.01324140645) (220,0.0240462097) (112,0.07303120093) (68,0.1480791338) (32,0.350581507) (16,0.6899796372) (8,1.189037888) (4,1.776980041) } -- cycle;
\addplot[color=convergence3,line width=.95pt,mark=none,forget plot] coordinates {(nan,nan) (4,1.874130716) (8,1.256172243) (16,0.7295900455) (32,0.3697595089) (64,0.1682060402) (108,0.08239141823) (304,0.01591477856) (2604,0.000923588624) (14916,7.798820107e-05) (45900,1.375694613e-05) (149860,1.809026626e-06) (1153852,3.747566658e-08) (4916608,2.961999824e-09) (10000000,7.130055355e-10) };
\addplot[fill=convergence4,fill opacity=.12,draw=none,forget plot] coordinates {(4,3.536466521) (8,2.615366101) (20,1.442797049) (48,0.6533379791) (128,0.2204415405) (200,0.1265288921) (308,0.06904779175) (536,0.02787140797) (1320,0.006527238006) (2116,0.003176307777) (3824,0.001267565159) (7552,0.0004256299633) (10772,0.0002370640614) (14480,0.0001442898508) (18896,9.142941714e-05) (23244,6.36107921e-05) (26948,4.887964569e-05) (29452,4.165576361e-05) (31244,3.743286118e-05) (33148,3.361962915e-05) (71532,8.462545169e-06) (168684,1.98373531e-06) (287296,7.32124545e-07) (422028,3.299251012e-07) (938032,6.615056938e-08) (1597604,2.41833434e-08) (2346840,1.069335098e-08) (3657572,3.361720946e-09) (5372884,8.781244746e-10) (7439220,1.868367232e-10) (10000000,2.808741825e-11) (10000000,6.748088557e-14) (7439220,4.488809696e-13) (5372884,2.109721038e-12) (3657572,8.076638908e-12) (2346840,2.569423522e-11) (1597604,5.841350782e-11) (938032,1.773467586e-10) (422028,1.266559767e-09) (287296,2.976097209e-09) (168684,8.14726917e-09) (71532,3.599860881e-08) (33148,1.687621367e-07) (31244,6.871051214e-07) (29452,1.37482427e-06) (26948,2.712558957e-06) (23244,5.973592751e-06) (18896,1.361191322e-05) (14480,3.154359387e-05) (10772,6.853268964e-05) (7552,0.0001527161088) (3824,0.0006023135231) (2116,0.001772221143) (1320,0.003783412541) (536,0.01425516645) (308,0.03813666177) (200,0.0815191969) (128,0.1541774799) (48,0.4657936884) (20,1.031174767) (8,1.880006533) (4,2.542582021) } -- cycle;
\addplot[color=convergence4,line width=.95pt,mark=none,forget plot] coordinates {(nan,nan) (4,3.039524271) (12,1.777485617) (24,1.067022128) (56,0.477125382) (136,0.1737581238) (252,0.07380768856) (680,0.01427821994) (2244,0.002252444453) (10152,0.0001702734975) (20048,4.673350818e-05) (67424,4.025265636e-06) (184340,6.96518033e-07) (278920,3.162814655e-07) (422028,1.266559767e-07) (938032,1.773467586e-08) (1965172,3.804603858e-09) (2720948,1.805332836e-09) (4117012,5.577702695e-10) (5700356,1.646449009e-10) (7662572,3.803116442e-11) (10000000,6.748088557e-12) };
\addplot[fill=convergence5,fill opacity=.12,draw=none,forget plot] coordinates {(4,20.37612134) (8,15.99728313) (16,11.35909092) (36,6.596234581) (76,3.490568272) (292,0.9487967546) (504,0.5915460721) (696,0.456968668) (1208,0.3037639023) (2244,0.1742912088) (3020,0.1243290567) (3400,0.1057565015) (3712,0.09261935378) (4060,0.08014876803) (4304,0.07272765274) (4436,0.06913059618) (6324,0.03677609401) (8500,0.01864541737) (11096,0.008615226939) (17812,0.001787231635) (23244,0.0008916193967) (39588,0.0002900117865) (96156,4.754420715e-05) (149860,1.693356564e-05) (247796,4.98259057e-06) (353392,2.334570635e-06) (567304,8.713502157e-07) (858376,3.257912359e-07) (1337784,8.609137237e-08) (1645572,3.928244878e-08) (1965172,1.780130242e-08) (2720948,2.859972574e-09) (3657572,3.126340625e-10) (4773296,2.436349789e-11) (6229364,1.0208148e-12) (7892632,3.181884536e-14) (10000000,4.321232456e-16) (10000000,1.122477355e-18) (7892632,9.026474449e-17) (6229364,3.16373708e-15) (4773296,7.838441444e-14) (3657572,9.817782297e-13) (2720948,8.584512932e-12) (1965172,5.13298199e-11) (1645572,1.114964878e-10) (1337784,2.409808197e-10) (858376,8.95024733e-10) (567304,2.379503477e-09) (353392,6.791134288e-09) (247796,1.625136208e-08) (149860,5.757070669e-08) (96156,1.587234442e-07) (39588,1.057819878e-06) (23244,3.910383918e-06) (17812,8.616459279e-06) (11096,3.794843792e-05) (8500,7.961402942e-05) (6324,0.0001618244264) (4436,0.0003443368611) (4304,0.0004586215308) (4060,0.001880199089) (3712,0.004058958988) (3400,0.006227585576) (3020,0.009427825165) (2244,0.01915170009) (1208,0.04672237314) (696,0.1233717478) (504,0.1956434262) (292,0.3596940579) (76,1.346266565) (36,2.659522944) (16,4.819548657) (8,6.844433756) (4,8.47651686) } -- cycle;
\addplot[color=convergence5,line width=.95pt,mark=none,forget plot] coordinates {(nan,nan) (4,14.4263191) (12,9.471239021) (20,7.053777342) (40,4.253115214) (1772,0.123530906) (2528,0.08427969384) (3300,0.0586790814) (4848,0.02865345845) (8252,0.008592874722) (11428,0.003476692433) (21272,0.0005026944839) (31244,0.0001834127667) (125488,8.750021086e-06) (323384,8.377198176e-07) (677484,1.594345323e-07) (910692,7.665141141e-08) (1419320,1.958408865e-08) (2024172,4.455770251e-09) (2720948,8.584512932e-10) (3657572,9.817782297e-11) (4773296,7.838441444e-12) (6229364,3.16373708e-13) (7892632,9.026474449e-15) (10000000,1.122477355e-16) };
\addlegendimage{color=convergence1,line width=.95pt,mark=none}
\addlegendentry{$\sigma=0$: $\widehat p=-1.335$}
\addlegendimage{color=convergence2,line width=.95pt,mark=none}
\addlegendentry{$\sigma=0.01$: $\widehat p=-1.934$}
\addlegendimage{color=convergence3,line width=.95pt,mark=none}
\addlegendentry{$\sigma=0.03$: $\widehat p=-8.515$}
\addlegendimage{color=convergence4,line width=.95pt,mark=none}
\addlegendentry{$\sigma=0.1$: $\widehat p=-13.914$}
\addlegendimage{color=convergence5,line width=.95pt,mark=none}
\addlegendentry{$\sigma=0.3$: $\widehat p=-14.773$}
\end{axis}
\end{tikzpicture}
  \end{subfigure}\hfill
  \begin{subfigure}[t]{0.49\textwidth}
    \centering
    \input{figures/residual_L4_rank2_gd_kl.tikz}
  \end{subfigure}

  \begin{subfigure}[t]{0.49\textwidth}
    \centering
    \input{figures/residual_L4_rank2_sgd_gap.tikz}
  \end{subfigure}\hfill
  \begin{subfigure}[t]{0.49\textwidth}
    \centering
    \input{figures/residual_L4_rank2_sgd_kl.tikz}
  \end{subfigure}
  \caption{Residual initialization $W_i^{(0)}=I+\sigma G_i$, rank-two target, $L=4$, ten run seeds per value of $\sigma$ and $10^7$ oracle calls. {\bf Top:} GD. {\bf Bottom:} Block SGD. {\bf Left:} Seed mean of $H$ against oracle calls, shaded by one standard deviation; the top figure legend gives the mean finite-window rate exponent $\widehat p$. {\bf Right:} $\norm{\nabla H}$ against $H$ for each seed. Markers show the fitting windows. Mean slopes $\widehat\theta$ are compared with $1-1/(2L)=0.875$. {\bf Note:} The top left plot is in log--log scale, while the bottom left one is in semi-log scale.}
  \label{fig:residual-crossover}
\end{figure}

\Cref{fig:residual-crossover} shows that the fitted slope depends on the initialization and method for the same rank-deficient target. At $L=4$, increasing the residual perturbation from $\sigma=0$ to $0.1$ lowers the mean GD slope from $0.874$ to $0.500$; the intermediate values at $\sigma=0.01$ and $0.03$ are $0.718$ and $0.556$. From the identity, block SGD gives $0.500$, compared with $0.874$ for GD, and converges faster per oracle call in this experiment. The first saved checkpoint satisfying $H\leq10^{-6}$ occurs after a mean of $3.43\cdot10^5$ oracle calls for GD and $8.07\cdot10^3$ for SGD over ten run seeds, a reduction by a factor of about $42$.

This suggests a more favorable local convergence regime for SGD from the identity. A plausible explanation is that updating only one factor generally breaks the adjacent balancedness identities $W_{i+1}^{\top}W_{i+1}=W_iW_i^{\top}$, allowing SGD to leave the near-balanced regime associated with larger fitted exponents. The effect depends on initialization: with balanced initialization at the same depth, GD and SGD give similar slopes, $0.875$ and $0.873$, respectively (\Cref{tab:rank2-exponents}).

Under residual initialization, deeper GD runs retained larger fitted KŁ slopes at small perturbation scales. For example, at $\sigma=0.01$, the mean slope was $0.500$ at $L=2,3$ and increased from $0.718$ at $L=4$ to $0.887$ at $L=6$ (\Cref{app:residual-crossover,tab:residual-crossover}). Under Gaussian initialization, the mean fitted slopes were close to $1/2$ for both methods at every tested depth, $L=2,\ldots,5$ (\Cref{app:gaussian-results}).

\section{Acknowledgements}
This work was supported by the French government, managed by the Agence Nationale de la Recherche, under the France 2030 program (PR[AI]RIE-PSAI) and the Investissements d'avenir program (PRAIRIE 3IA Institute) [ANR-23-IACL-0008].

\clearpage

\bibliographystyle{agsm-linked}
\bibliography{MainPerso,local}

\appendix
\section{Differentiating the product}
\label{app:differentiating-product}

We derive the gradient formula in \eqref{eq:gradient} for the loss $H(W) = \norm{P(W)-M}_{\mathrm F}^2$. Recall the prefix and suffix products
\[
  \Gamma_i = W_{i-1}\cdots W_1 \in \reals^{d_{i-1}\times d_0}, \qquad
  \Lambda_i = W_L\cdots W_{i+1} \in \reals^{d_L\times d_i}.
\]
Empty products are identities: $\Gamma_1 = I_{d_0}$ and $\Lambda_L = I_{d_L}$. In this notation $P = \Lambda_i W_i\Gamma_i$.

We fix a perturbation $\Delta_i \in \reals^{d_i\times d_{i-1}}$. Holding all other factors fixed gives
\[
  P(W_1,\ldots,W_i+t\Delta_i,\ldots,W_L)
  = P+t\Lambda_i\Delta_i\Gamma_i.
\]
Since $M$ is fixed, the corresponding residual is $R+t\Lambda_i\Delta_i\Gamma_i$, where $R=P-M$. With the Frobenius inner product $\langle A,B\rangle_{\mathrm F} \triangleq \tr(A^{\top} B)$, we have
\[
  \left.\frac{\mathrm d}{\mathrm dt}\norm{A+tB}_{\mathrm F}^2
  \right|_{t=0} = 2\langle A,B\rangle_{\mathrm F}.
\]
Thus cyclicity of the trace yields
\[
  \begin{aligned}
    \left.\frac{\mathrm d}{\mathrm dt}
      H(W_1,\ldots,W_i+t\Delta_i,\ldots,W_L)\right|_{t=0}
      &= 2\tr(R^{\top}\Lambda_i\Delta_i\Gamma_i) \\
      &= 2\tr(\Gamma_i R^{\top}\Lambda_i\Delta_i) \\
      &= \langle 2\Lambda_i^{\top} R\Gamma_i^{\top},
        \Delta_i\rangle_{\mathrm F}.
  \end{aligned}
\]
By the defining property of the gradient,
\[
  \nabla_{W_i}H = 2\Lambda_i^{\top} R\Gamma_i^{\top}.
\]
The right-hand side has dimensions $d_i\times d_{i-1}$, as required. Equipping the space of factor tuples with the sum of the Frobenius inner products, the full gradient is
$\nabla H=(\nabla_{W_1}H,\ldots,\nabla_{W_L}H)$, and hence
\[
  \norm{\nabla H}^2
  = \sum_{i=1}^L \norm{\nabla_{W_i}H}_{\mathrm F}^2.
\]

\section{Extension to Matrix Sensing Proofs}
\label{app:extension-proofs}
In this appendix, we provide the missing proofs for results presented in \Cref{sec:matrix-sensing}. They follow largely those presented in \Cref{sec:kl} and are given for completeness.

\subsection{Preliminaries}\label{app:prelim-proofs}
\begin{lemma*}
If $W_1,W_L\neq 0$, then
\[
  \norm{\nabla \tilde H(W)}\ \ge\ \frac{\sigma_r\norm{\tilde R_T}_{\mathrm F}-2\norm{\tilde R}_{\mathrm F}\norm{R}_{\mathrm F}}{\max(\norm{W_1}_{\op},\norm{W_L}_{\op})}.
\]
\end{lemma*}
\begin{proof}
  Set $B=\max(\norm{W_1}_{\mathrm{op}},
  \norm{W_L}_{\mathrm{op}})$. As in the proof of
  \Cref{lem:tangential-first-order}, the thin SVD of $M$ gives
  \[
    \norm{\tilde RM\T}_{\mathrm F}
    \geq \sigma_r\norm{\tilde RV}_{\mathrm F},
    \qquad
    \norm{M\T\tilde R}_{\mathrm F}
    \geq \sigma_r\norm{U\T\tilde R}_{\mathrm F}.
  \]
  Using $P=M+R$ and the reverse triangle inequality, we obtain
  \[
    \max\bigl(\norm{\tilde RP\T}_{\mathrm F},
              \norm{P\T\tilde R}_{\mathrm F}\bigr)
    \geq \sigma_r
    \max\bigl(\norm{\tilde RV}_{\mathrm F},
              \norm{U\T\tilde R}_{\mathrm F}\bigr)
    -\norm{\tilde R}_{\mathrm F}\norm{R}_{\mathrm F}.
  \]
  By \eqref{eq:gradient-F}, the endpoint gradient blocks satisfy
  \[
    B\norm{\nabla \tilde H(W)}
    \geq 2\max\bigl(\norm{\tilde RP\T}_{\mathrm F},
                   \norm{P\T\tilde R}_{\mathrm F}\bigr).
  \]
  Combining these estimates with
  \eqref{eq:tangential-residual-identities}, applied to $\tilde R$,
  yields
  \[
    B\norm{\nabla \tilde H(W)}
    \geq \sigma_r\norm{\tilde R_T}_{\mathrm F}
      -2\norm{\tilde R}_{\mathrm F}\norm{R}_{\mathrm F},
  \]
  as claimed.
\end{proof}

\begin{lemma*}
  For $W=(W_1,\ldots,W_L)$, we have
  \[
    (\tfrac12\nabla_{W_L}\tilde H(W))\cdots(\tfrac12\nabla_{W_1}\tilde H(W))
    =\tilde R\,(P\T\tilde R)^{L-1}\triangleq\tilde Q,
    \quad \text{and} \quad
    \norm{\nabla \tilde H(W)}\ \ge\ 2\sqrt{L}\,\sigma_1(\tilde Q)^{1/L}.
  \]
\end{lemma*}

\begin{proof}
    By~\eqref{eq:gradient-F}, $\frac12\nabla_{W_i}\tilde H=\Lambda_i\T \tilde R\Gamma_i\T$. For $2\leq i\leq L$, the adjacent products satisfy
    \[
    \Lambda_{i-1}\Gamma_i=(W_L\cdots W_i)(W_{i-1}\cdots W_1)=P.
    \]
    Using $\Lambda_L=I_{d_L}$ and $\Gamma_1=I_{d_0}$ gives
    \[
    (\tfrac12\nabla_{W_L}\tilde H)\cdots(\tfrac12\nabla_{W_1}\tilde H)
    =\tilde R(\Gamma_L\T\Lambda_{L-1}\T)\tilde R\cdots
      (\Gamma_2\T\Lambda_1\T)\tilde R
    =\tilde R(P\T \tilde R)^{L-1}.
    \]
    By submultiplicativity of the Frobenius norm and $\norm{A}_{\mathrm{op}}\leq\norm{A}_{\mathrm F}$, we obtain
    \[
    \prod_{i=1}^L\norm{\nabla_{W_i}\tilde H}_{\mathrm F} \geq \norm{\nabla_{W_L}\tilde H\cdots\nabla_{W_1}\tilde H}_{\mathrm F} \geq \norm{\nabla_{W_L}\tilde H\cdots\nabla_{W_1}\tilde H}_{\mathrm{op}}
    = 2^L\sigma_1(\tilde Q).
    \]
    The arithmetic--geometric mean inequality then yields
    \[
    \norm{\nabla \tilde H}^2
    \geq L\prod_{i=1}^L\norm{\nabla_{W_i}\tilde H}_{\mathrm F}^{2/L}
    \geq 4L\,\sigma_1(\tilde Q)^{2/L}.
    \]
\end{proof}
 
\begin{lemma*}
  Let $\tilde Q_N\triangleq\tilde R_N (R^\top\tilde R_N)^{L-1}$. Assuming $R\neq0$,
  \begin{equation}\tag{\ref{eq:pert}}
    \norm{\tilde Q-\tilde Q_N}_{\mathrm F}\ \le\ (2^L-1)\,\lambda_{\max}^{L-1}\norm{\tilde R_T}_{\mathrm F}\norm{R}_{\mathrm F}^{2L-2}
    +\sum_{j=1}^{L-1}\binom{L-1}{j}\norm{M}_{\mathrm F}^{\,j}\,\lambda_{\max}^{L-1-j}\,\norm{\tilde R_T}_{\mathrm F}^{\,j+1}\,\norm{R}_{\mathrm F}^{2L-2-2j},
  \end{equation}
  and
  \begin{equation}\tag{\ref{eq:trace}}
    \sigma_1(\tilde Q_N)\ \ge\ \frac{1}{\norm{R}_{\mathrm F}}\left(\frac{\tilde H(W)-\norm{R}_{\mathrm F}\norm{\tilde R_T}_{\mathrm F}}{s}\right)_+^{L}.
  \end{equation}
\end{lemma*}

\begin{proof}
  If $L=1$, then $\tilde Q=\tilde R$ and $\tilde Q_N=\tilde R_N$, so the estimate reduces to $\norm{\tilde R_T}_{\mathrm F}\leq2\norm{\tilde R_T}_{\mathrm F}$. Assuming $L\geq2$, since $P\T=R\T+M\T$, we expand
  \[
    \tilde Q=\tilde R\underbrace{(R\T+M\T)\tilde R\cdots(R\T+M\T)\tilde R}_{L-1\text{ factors of }P\T \tilde R}
      =\sum_{S\subseteq\{1,\ldots,L-1\}}T_S,
  \]
  where $S$ records the positions at which $M\T$ is selected. More precisely,
  \[
    T_S=\tilde RB_1\tilde R\cdots B_{L-1}\tilde R, \qquad
    B_i=\begin{cases}
      M\T,&i\in S,\\
      R\T,&i\notin S.
    \end{cases}
  \]
  All products retain their original order.

  For $S=\varnothing$, we have $T_{\varnothing}=\tilde R(R\T \tilde R)^{L-1}$, which contains $2L-1$ residual factors. Substituting $\tilde R=\tilde R_N+\tilde R_T$ in each of them, the term containing only $R$ and $\tilde R_N$ is $\tilde Q_N$. Each of the other $2^{L}-1$ terms contains at least one $\tilde R_T$. Submultiplicativity and $\norm{\tilde R_N}_{\mathrm F},\norm{\tilde R_T}_{\mathrm F}\leq\norm{\tilde R}_{\mathrm F}\leq\lambda_{\max}\norm{R}_{\mathrm F}$ therefore give
  \[
    \norm{T_{\varnothing}-\tilde Q_N}_{\mathrm F}
    \leq(2^{L}-1)\norm{\tilde R_T}_{\mathrm F}\norm{\tilde R}_{\mathrm F}^{L-1}\norm{R}_{\mathrm F}^{L-1}
    \leq\lambda_{\max}^{L-1}(2^{L}-1)\norm{\tilde R_T}_{\mathrm F}\norm{R}_{\mathrm F}^{2L-2}.
  \]
  This is bounded by the first term in \eqref{eq:pert}.

  Now, fix $S$ with $\lvert S\rvert=j>0$. The product $T_S$ contains $j$ copies of $M\T$ and $2L-1-j$ residual factors. Each $M\T$ is immediately preceded and followed by an $\tilde R$. By \eqref{eq:tilde-tangential-residual-identities}, $\tilde RM\T=\tilde R_TM\T$ and $M\T \tilde R=M\T \tilde R_T$, so these neighboring residual factors can all be replaced by $\tilde R_T$. Thus, at least $j+1$ residual factors can be replaced by $\tilde R_T$. Bounding every remaining $\tilde R$ norm by $\lambda_{\max}\norm{R}_{\mathrm F}$ gives
  \[
    \norm{T_S}_{\mathrm F}
    \leq\lambda_{\max}^{L-1-j}\norm{M}_{\mathrm F}^j\norm{\tilde R_T}_{\mathrm F}^{j+1}
      \norm{R}_{\mathrm F}^{2L-2-2j}.
  \]
  There are $\binom{L-1}{j}$ subsets of size $j$. Summing these bounds over $j=1,\ldots,L-1$ and adding the estimate for $T_{\varnothing}-\tilde Q_N$ proves \eqref{eq:pert} by the triangle inequality. Finally, for $\tilde Q_N$'s singular values, we have
  \[
    \tr (R\T \tilde R_N) = \langle R, \tilde R_N \rangle = \tilde H(W) - \langle R, \tilde R_T \rangle \geq \tilde H(W) - \norm{R}_{\mathrm F}\norm{\tilde R_T}_{\mathrm F}.
  \]
  Since $R\T \tilde R_N$ has rank at most $s$, we have $\rho(R\T \tilde R_N)\ge |\tr (R\T \tilde R_N)|/s$. Next, $R^\top\tilde Q_N=(R\T \tilde R_N)^L$, so
  \[
    \sigma_1(\tilde Q_N)\ \ge\ \frac{\norm{(R\T \tilde R_N)^L}_{\op}}{\norm{R}_{\op}}\ \ge\ \frac{\rho(R\T \tilde R_N)^L}{\norm{R}_{\mathrm F}} \geq \frac{1}{\norm{R}_{\mathrm F}}\left(\frac{\tilde H(W) - \norm{R}_{\mathrm F}\norm{\tilde R_T}_{\mathrm F}}{s}\right)^L_+,
  \]
  which is the desired result.
\end{proof}

\section{Experimental protocol}
\label{app:experimental-protocol}

This appendix gives the initialization, step calibration and fitting details for \Cref{sec:experiments-setup}. A separate target seed, fixed to $2$, determines the orthogonal matrices $U,V$. Thus the target is fixed for each rank across depths, initialization schemes, scales, methods and run seeds. The ten run seeds determine initialization perturbations and, for SGD, block sampling; they are not ten independent target draws.

\begin{table}[ht]
  \centering
  \footnotesize
  \setlength{\tabcolsep}{4pt}
  \caption{Experiments used in \Cref{sec:numerical-experiments}. The target rank is given explicitly because scale sets, budgets and checkpoint counts can differ between ranks. Every listed scale uses both methods and ten run seeds. Balanced steps use the factor $1/2$; Gaussian and residual steps use the automatic rule below.}
  \label{tab:sweeps}
\begin{tabular}{@{}l c c l c r r r@{}}
\toprule
Initialization & rank & $L$ & $\sigma$ & budget & ckpts & runs \\
\midrule
Balanced & 2, 4 & 2--6 & --- & $10^{4}$ & 160 & 200 \\
\midrule
Residual & 2 & 2 & 0, 0.0001, 0.001, 0.01, 0.03 & $10^{6}$ & 500 & 100 \\
Residual & 2 & 3--5 & 0, 0.01, 0.03, 0.1, 0.3 & $10^{7}$ & 500 & 300 \\
Residual & 2 & 6 & 0, 0.01, 0.03, 0.1, 0.3 & $10^{8}$ & 500 & 100 \\
Residual & 4 & 2 & 0, 0.0001, 0.001, 0.003, 0.01, 0.03 & $10^{3}$ & 500 & 120 \\
Residual & 4 & 3--4 & 0, 0.001, 0.003, 0.01, 0.03, 0.1 & $10^{4}$ & 500 & 240 \\
Residual & 4 & 5--6 & 0, 0.001, 0.003, 0.01, 0.03, 0.1 & $10^{5}$ & 500 & 240 \\
\midrule
Gaussian & 2 & 2 & 0.1, 0.2, 0.3, 0.4 & $10^{6}$ & 500 & 80 \\
Gaussian & 2 & 3 & 0.2, 0.3, 0.4, 0.5 & $10^{8}$ & 1000 & 80 \\
Gaussian & 2 & 4 & 0.3, 0.4, 0.5, 0.6 & $10^{8}$ & 1000 & 80 \\
Gaussian & 2 & 5 & 0.5, 0.6, 0.7, 0.8 & $10^{10}$ & 1000 & 80 \\
Gaussian & 4 & 2 & 0.1, 0.2, 0.3, 0.4 & $10^{3}$ & 500 & 80 \\
Gaussian & 4 & 3 & 0.2, 0.3, 0.4, 0.5 & $10^{4}$ & 1000 & 80 \\
Gaussian & 4 & 4 & 0.3, 0.4, 0.5, 0.6 & $10^{6}$ & 1000 & 80 \\
Gaussian & 4 & 5 & 0.5, 0.6, 0.7 & $10^{7}$ & 1000 & 60 \\
\bottomrule
\end{tabular}

\end{table}

\subsection{Balanced initialization} Write $M=U\diag(\sigma_j)V^{\top}$ with a full SVD and $r=\rank M$. To initialize $W^{(0)}$, we start from a perturbed target given by $\widetilde M=U\diag(\widetilde\sigma_j)V^{\top}$, where $\widetilde\sigma_j=(1+\delta s_j)\sigma_j$ for $j\leq r$ and $\widetilde\sigma_j=\delta$ for $j>r$, with $\delta=0.1$ and independent signs $s_j\in\{-1,1\}$. With $D=\diag(\widetilde\sigma_j^{1/L})$ we set
\[
  \overline W_1=DV^{\top},\qquad
  \overline W_i=D\quad(1<i<L),\qquad
  \overline W_L=UD.
\]
Then $W_i^{(0)}=\overline W_i+\Delta_i$, where the matrices $\Delta_i$ are sampled with independent standard Gaussian entries and then jointly rescaled so that $\sum_{i=1}^L\norm{\Delta_i}_{\mathrm F}^2=0.01^2$.

\subsection{Learning rates}
\label{app:step-calibration}
All learning rates are selected once at initialization and remain constant throughout a run. Let
\[
  \ell_0=2LS^{2L-2}+2(L-1)\norm{R(W^{(0)})}_{\mathrm F}S^{L-2},
  \qquad S=\max_i\norm{W_i^{(0)}}_{\mathrm{op}},
\]
be an analytic bound on the Hessian norm at initialization. For balanced initialization, we use
\[
  \ell_{\mathrm{bal}}=\max\{\ell_0,\varepsilon_{\mathrm{mach}}\},
  \qquad
  \eta_{\mathrm{GD}}=\frac{1}{2\ell_{\mathrm{bal}}},\qquad
  \eta_{\mathrm{SGD}}=\frac{1}{2L\ell_{\mathrm{bal}}}.
\]
For residual and Gaussian initialization, we use
\[
  \ell_{\mathrm{eff}}=\max\left\{\ell_0,\;2L\norm{M}_{\mathrm{op}}^{2-2/L},\;\varepsilon_{\mathrm{mach}}\right\},
  \qquad
  \eta_{\mathrm{GD}}=\frac{1}{\ell_{\mathrm{eff}}},\qquad
  \eta_{\mathrm{SGD}}=\frac{1}{L\ell_{\mathrm{eff}}}.
\]
The target-curvature term is the Hessian norm at a balanced exact factorization; here it equals $2L$ because $\norm{M}_{\mathrm{op}}=1$. It prevents arbitrarily large rates when Gaussian initial factors are small. The unbiased block oracle has exact strong-growth parameter $L$, explaining the additional factor $L$ in the SGD denominator. For all three initialization schemes, $\eta_{\mathrm{GD}}=L\eta_{\mathrm{SGD}}$, so paired GD and SGD runs have the same coefficient on an updated raw gradient block, although GD updates all blocks and SGD only one.

\subsubsection{Conditional SGD rate comparison} To justify the rate comparison in the main text, we suppose a fixed constant $\ell$ bounds smoothness along every possible update segment, and $\norm{\nabla H(W^{(k)})}\geq cH(W^{(k)})^\theta$ holds almost surely at every iterate with the same $c>0$ and $\theta\in[1/2,1)$. For an unbiased oracle satisfying $\mathbb E[\norm{g_k}^2\mid\mathcal F_k]\leq\rho\norm{\nabla H(W^{(k)})}^2$, smoothness gives, for $0<\eta\leq1/(\ell\rho)$,
\[
  \mathbb E[H(W^{(k+1)})\mid\mathcal F_k]
  \leq H(W^{(k)})-\eta\left(1-\frac{\ell\rho\eta}{2}\right)\norm{\nabla H(W^{(k)})}^2
  \leq H(W^{(k)})-\frac{\eta c^2}{2}H(W^{(k)})^{2\theta}.
\]
This is the strong-growth specialization of the expected-gap recursion in \citet[Lemma~1]{fatkhullinSharpAnalysisStochastic2022}. Writing $\delta_k=\mathbb E [H(W^{(k)})]$, Jensen's inequality yields $\delta_{k+1}\leq\delta_k-(\eta c^2/2)\delta_k^{2\theta}$, since $2\theta\geq1$. Hence $\delta_k=O(k^{-1/(2\theta-1)})$ for $\theta>1/2$, and the decay is geometric for $\theta=1/2$, consistent with \citet[Theorem~4]{vaswaniFastFasterConvergence2019}. These are conditional theoretical comparisons: the initial estimate $\ell_{\mathrm{eff}}$ alone does not supply the required uniform smoothness and K{\L} constants.

\subsection{Checkpoints and eligibility} The full gradient \eqref{eq:gradient} is evaluated, without being charged to the training budget, at logarithmically spaced checkpoints, with counts given in \Cref{tab:sweeps}. A checkpoint is eligible for fitting when five conditions hold:
\begin{itemize}[leftmargin=*]
  \item $H$ and $\norm{\nabla H}$ are finite and positive;
  \item the residual exceeds the roundoff floor $100\,\varepsilon_{\mathrm{mach}}(\norm{M}_{\mathrm F}+\prod_i\norm{W_i}_{\mathrm F})$;
  \item the iterate is not a floating-point fixed point of the update;
  \item the representable update differs from the intended update by at most $1\%$ in relative norm, as specified below;
  \item for full-rank targets, $H\leq\sigma_r^2/16$, the neighborhood of \Cref{cor:full-rank-target}.
\end{itemize}

For the update-accuracy check, write $G_i=\nabla_{W_i}H$, let $\alpha=\eta$ for GD and $\alpha=L\eta$ for SGD, and define $\Delta_i=\mathrm{fl}(W_i-\alpha G_i)-W_i$. We require
\[
  \frac{\bigl(\sum_i\norm{\Delta_i/\alpha+G_i}_{\mathrm F}^2\bigr)^{1/2}}
       {\bigl(\sum_i\norm{G_i}_{\mathrm F}^2\bigr)^{1/2}}
  \leq0.01.
\]
Pooling all blocks gives the relative root-mean-square update error under uniform block sampling. This check detects partial absorption of updates before every coordinate becomes stationary. These diagnostics affect fitting only; training continues with its original updates, and excluded checkpoints remain plotted. They do not rule out every source of floating-point error.

\subsection{Fitting windows} For each run, $\widehat\theta$ is the ordinary least-squares slope of $\log\norm{\nabla H(W^{(j)})}$ on $\log H(W^{(j)})$ over the latest eligible checkpoints. Starting from the last eligible checkpoint, earlier eligible checkpoints with distinct gap values are added until the window holds at least six points and $H_{\max}/H_{\min}\geq10$. If both conditions cannot be met, the fit is unavailable.

The rate exponent $\widehat p$ is the slope of $\log H$ on $\log k$ over the eligible checkpoints in the last decade of oracle calls ending at the last eligible checkpoint. For full-rank targets we report instead the linear rate $\widehat\lambda$ from $\log H=b-\lambda k$, where $k$ counts oracle calls. A rate fit requires at least six checkpoints with distinct call counts. The K{\L} and rate fits therefore use separately selected windows. Seed means and sample standard deviations are reported only when all ten seeds in a cell yield the corresponding fit. A cell is identified by initialization, depth, rank, scale, method and calibration policy; computed learning rates may vary across seeds within a cell. Identity-initialized GD is deterministic for the fixed target, so its ten repeated runs have zero standard deviation up to rounding.

\section{Additional numerical results}
\label{app:additional-numerical-results}

\Cref{tab:sweeps} lists the scale sets and budgets. All 1920 runs, grouped into 192 cells, completed without non-finite objectives or gradients. Gaussian results cover $L=2,\ldots,5$; balanced and residual results cover $L=2,\ldots,6$. \Cref{tab:full-rank-summary} gives the full-rank results. Every full-rank residual run reaches a final gap below $10^{-24}$.

\begin{table}[ht]
  \centering
  \scriptsize
  \setlength{\tabcolsep}{1.5pt}
  \caption{Full-rank targets: ranges of mean K{\L} slopes $\widehat\theta$ and linear rates $\widehat\lambda$ per block-gradient oracle call over the scales at each depth, using cells with fits from all ten seeds. Balanced initialization has one cell per method and depth. Unavailable cells are omitted from the ranges; dashes mark depths outside the corresponding experiment.}
  \label{tab:full-rank-summary}
  \resizebox{\linewidth}{!}{
\begin{tabular}{@{}l c *{5}{c}@{}}
\toprule
 & & \multicolumn{5}{c}{$\widehat\theta$ range} \\
\cmidrule(l){3-7}
Initialization & method & $L=2$ & $L=3$ & $L=4$ & $L=5$ & $L=6$ \\
\midrule
Balanced & GD & $0.50000$ & $0.50000$ & $0.50000$ & $0.50000$ & $0.50000$ \\
 & SGD & $0.50000$ & $0.50000$ & $0.50000$ & $0.50000$ & $0.50000$ \\
\midrule
Residual & GD & $[0.50000,0.50001]$ & $[0.50000,0.50003]$ & $[0.50000,0.50016]$ & $[0.50000,0.50011]$ & $0.50000$ \\
 & SGD & $[0.50004,0.50007]$ & $[0.49998,0.50004]$ & $[0.49999,0.50002]$ & $[0.49999,0.50012]$ & $[0.50000,0.50003]$ \\
\midrule
Gaussian & GD & $[0.50000,0.50009]$ & $[0.50000,0.50013]$ & $[0.50000,0.50003]$ & $[0.50000,0.50003]$ & --- \\
 & SGD & $[0.50000,0.50052]$ & $[0.50005,0.50020]$ & $[0.49995,0.50004]$ & $[0.50000,0.50004]$ & --- \\
\midrule
 & & \multicolumn{5}{c}{$\widehat\lambda$ range} \\
\cmidrule(l){3-7}
Initialization & method & $L=2$ & $L=3$ & $L=4$ & $L=5$ & $L=6$ \\
\midrule
Balanced & GD & $0.276$ & $0.140$ & $0.0916$ & $0.0675$ & $0.0533$ \\
 & SGD & $0.258$ & $0.130$ & $0.0855$ & $0.0631$ & $0.0499$ \\
\midrule
Residual & GD & $[0.236,0.254]$ & $[0.0484,0.108]$ & $[0.0185,0.0662]$ & $[0.00855,0.0470]$ & $[0.00363,0.0362]$ \\
 & SGD & $[0.245,0.267]$ & $[0.0476,0.109]$ & $[0.0186,0.0653]$ & $[0.00830,0.0455]$ & $[0.00369,0.0352]$ \\
\midrule
Gaussian & GD & $[0.147,0.714]$ & $[0.0136,0.303]$ & $[0.000601,0.0554]$ & $[0.0000289,0.000752]$ & --- \\
 & SGD & $[0.130,0.579]$ & $[0.0131,0.258]$ & $[0.000584,0.0519]$ & $[0.0000289,0.000658]$ & --- \\
\bottomrule
\end{tabular}
}
\end{table}

\subsection{Residual initialization: dependence on depth and perturbation}
\label{app:residual-crossover}

\begin{table}[ht]
  \centering
  \small
  \caption{Mean K{\L} slope $\widehat\theta$ over ten run seeds for residual initialization $W_i^{(0)}=I+\sigma G_i$ and rank-two targets, using automatic constant learning rates. Bold entries lie within $0.005$ of $1-1/(2L)$, and --- marks scales outside the corresponding experiment. Paired GD and SGD runs use the same raw-block coefficient $1/\ell_{\mathrm{eff}}$.}
  \label{tab:residual-crossover}
\begin{tabular}{@{}c c *{7}{c}@{}}
\toprule
$L$ & $1-\frac{1}{2L}$ & \multicolumn{7}{c}{$\sigma$} \\
\cmidrule(l){3-9}
 & & 0 & 0.0001 & 0.001 & 0.01 & 0.03 & 0.1 & 0.3 \\
\midrule
\multicolumn{9}{@{}l}{\emph{GD}} \\
2 & 0.750 & 0.500 & 0.504 & 0.500 & 0.500 & 0.500 & --- & --- \\
3 & 0.833 & 0.856 & --- & --- & 0.500 & 0.500 & 0.500 & 0.500 \\
4 & 0.875 & \textbf{0.874} & --- & --- & 0.718 & 0.556 & 0.500 & 0.500 \\
5 & 0.900 & \textbf{0.900} & --- & --- & 0.852 & 0.673 & 0.503 & 0.501 \\
6 & 0.917 & \textbf{0.917} & --- & --- & 0.887 & 0.721 & 0.500 & 0.535 \\
\midrule
\multicolumn{9}{@{}l}{\emph{block SGD}} \\
2 & 0.750 & 0.500 & 0.500 & 0.500 & 0.500 & 0.500 & --- & --- \\
3 & 0.833 & 0.500 & --- & --- & 0.500 & 0.500 & 0.500 & 0.500 \\
4 & 0.875 & 0.500 & --- & --- & 0.500 & 0.500 & 0.500 & 0.500 \\
5 & 0.900 & 0.544 & --- & --- & 0.505 & 0.517 & 0.500 & 0.506 \\
6 & 0.917 & 0.521 & --- & --- & 0.526 & 0.612 & 0.567 & 0.535 \\
\bottomrule
\end{tabular}

\end{table}

\Cref{tab:residual-crossover} gives the complete crossover table summarized in \Cref{sec:experiments-results}; \Cref{fig:residual-crossover} illustrates the behavior at $L=4$.

\subsubsection{Perturbation size and depth.} Increasing the residual perturbation generally lowers the fitted GD slope towards $1/2$, although the transition need not be monotone. At $\sigma=0.01$, GD gives $\widehat\theta=0.500$, $0.500$, $0.718$, $0.852$, $0.887$ for $L=2,\ldots,6$; at $\sigma=0.03$, the corresponding values are $0.500$, $0.500$, $0.556$, $0.673$, $0.721$. Deeper factorizations therefore retain slopes closer to the degenerate reference under these small perturbations. At $\sigma=0.1$, the means are close to $1/2$ for every tested depth $L=3,\ldots,6$.

\subsubsection{Identity initialization and finite-window effects.} At $\sigma=0$, GD gives $\widehat\theta=0.500$, $0.856$, $0.874$, $0.900$, $0.917$ for $L=2,\ldots,6$. Its rate exponents at $L=4,5,6$ are $-1.335$, $-1.250$, $-1.200$, close to $-L/(L-1)$. At $L=2$ the late fitting window instead has slope close to $1/2$. At $L=3$, the fitted slope $0.856$ exceeds the reference $5/6$, and the rate exponent is $-1.772$, against $-1.5$. These finite-window fits do not certify an asymptotic exponent, and the numerical eligibility checks do not eliminate all precision effects.

\subsubsection{Block SGD} At $L\leq4$, all residual SGD cells have mean slopes within $0.001$ of $1/2$, including identity initialization. At $L=5,6$, the means range from $0.500$ to $0.612$, with larger seed variation. From the identity, SGD gives $0.544\pm0.094$ at $L=5$ and $0.521\pm0.068$ at $L=6$, whereas GD gives $0.900$ and $0.917$. This difference persists when both methods have the same raw-block coefficient; it cannot be attributed to a larger SGD block-step parameter. A plausible interpretation is that updating only one factor at a time generally breaks the balancedness identities $W_{i+1}^{\top}W_{i+1}=W_iW_i^{\top}$, allowing SGD to leave the near-balanced regime associated with larger fitted K{\L} slopes. This interpretation depends on the initialization: under balanced initialization at $L=4$, GD and SGD retain similar slopes, $0.875$ and $0.873$, respectively (\Cref{tab:rank2-exponents}).

\subsection{Gaussian initialization}
\label{app:gaussian-results}
In the Gaussian rank-two case, for $L=2,3,4,5$, all mean slopes are within $0.001$ of $1/2$ for both methods, well below the degenerate reference $1-1/(2L)$. At $L=5$, GD needs more than $10^9$ oracle calls before the fitted slope consistently approaches $1/2$.

\begin{figure}[ht]
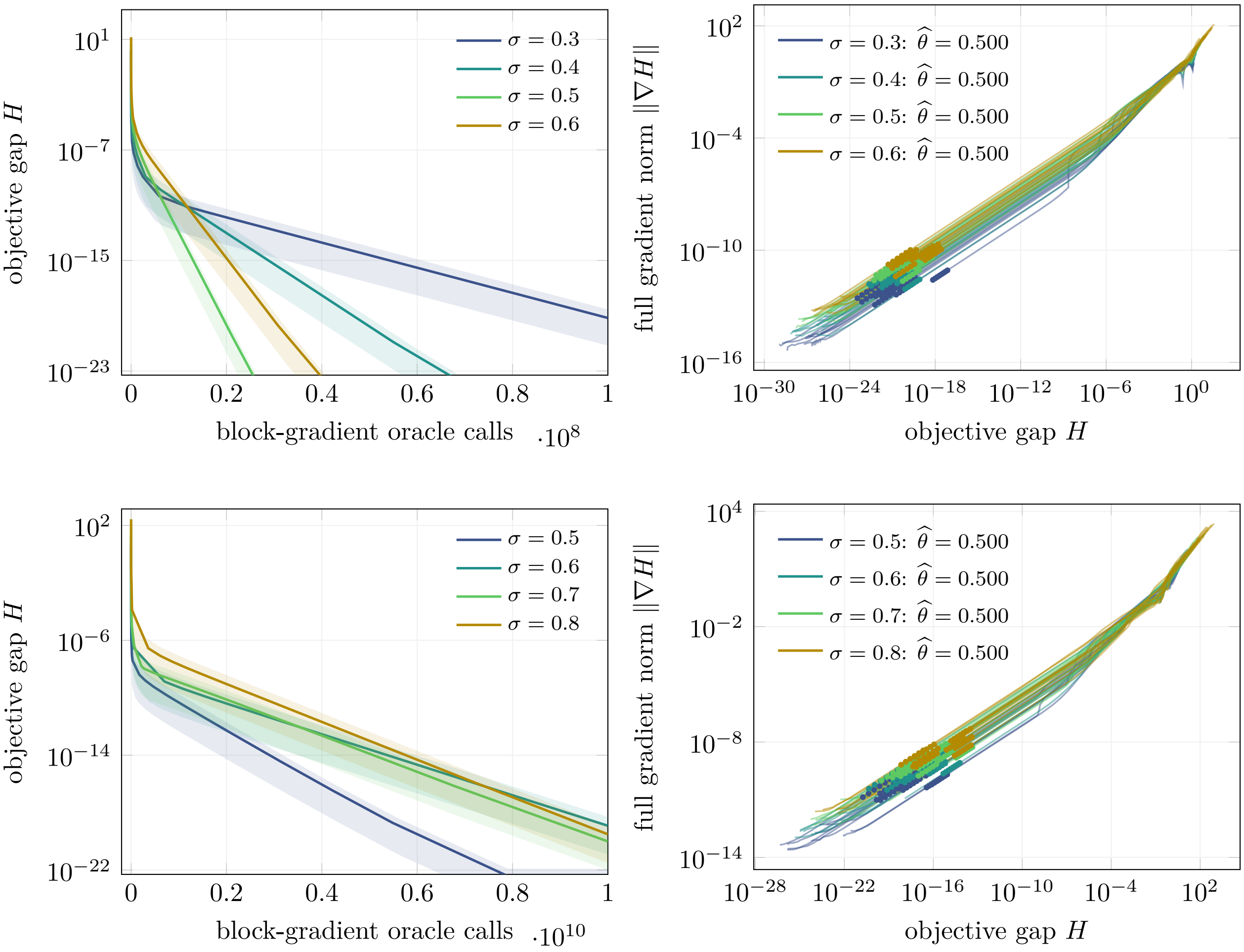

  \centering
  \begin{subfigure}[t]{0.49\textwidth}
    \centering
    \input{figures/gaussian_L4_rank2_gd_gap.tikz}
  \end{subfigure}\hfill
  \begin{subfigure}[t]{0.49\textwidth}
    \centering
    \input{figures/gaussian_L4_rank2_gd_kl.tikz}
  \end{subfigure}

  \begin{subfigure}[t]{0.49\textwidth}
    \centering
    \input{figures/gaussian_L5_rank2_gd_gap.tikz}
  \end{subfigure}\hfill
  \begin{subfigure}[t]{0.49\textwidth}
    \centering
    \input{figures/gaussian_L5_rank2_gd_kl.tikz}
  \end{subfigure}
  \caption{Gaussian initialization, rank-two targets, GD, ten run seeds per scale, with automatic constant learning rates. {\bf Top:} $L=4$. {\bf Bottom:} $L=5$. {\bf Left:} Mean objective gap against block-gradient oracle calls, shaded by one standard deviation in semi-log scale. {\bf Right:} Gradient norm against objective gap for each seed; markers identify fitting windows. Legends report mean fitted K{\L} slopes. The heterogeneous $L=5$ trajectories should be interpreted with the finite-window caveat in the text.}
  \label{fig:gaussian-rank2}
\end{figure}

\clearpage

\end{document}